\documentclass{article}

\usepackage[eandd, final]{neurips_2026}

\usepackage[utf8]{inputenc} %
\usepackage[T1]{fontenc}    %
\usepackage{hyperref}       %
\usepackage{url}            %
\usepackage{booktabs}       %
\usepackage{amsfonts}       %
\usepackage{nicefrac}       %
\usepackage{microtype}      %
\usepackage{xcolor}         %

\usepackage{graphicx}
\usepackage{tabularx}
\usepackage{algorithm}
\usepackage{algpseudocode}
\usepackage{amsmath, amssymb, bm}
\usepackage{enumitem}
\usepackage{lipsum}

\usepackage{makecell}
\usepackage{multirow}
\usepackage{siunitx}
\usepackage[most]{tcolorbox}
\usepackage{array}
\usepackage{float}
\usepackage{placeins}
\usepackage{adjustbox}
\newcolumntype{L}[1]{>{\raggedright\arraybackslash}p{#1}}

\newtcolorbox{promptbox}[1]{
  colback=gray!3,
  colframe=gray!45,
  arc=2mm,
  boxrule=0.4pt,
  left=6pt,
  right=6pt,
  top=6pt,
  bottom=6pt,
  title=#1,
  fonttitle=\bfseries,
  coltitle=black,
  colbacktitle=gray!12,
  breakable
}

\title{The Ruler and the Judge: Benchmark-Conditional Evaluation of LLM-as-a-Judge}

\author{%
  Adri\'{a}n Ghajari,
  Alejandro Benito-Santos,
  V\'{\i}ctor Fresno \\
  NLP\&IR Group\\
  Universidad Nacional de Educaci\'{o}n a Distancia (UNED)\\
  \texttt{\{aghajari,al.benito,vfresno\}@lsi.uned.es}
}

\begin{document}

\maketitle

\begin{abstract}
LLM judges are increasingly used to rank systems and validate claimed improvements, but their validation often reduces to a single question: how well do judge scores correlate with aggregated human ratings? We argue that this question is too fragile. A judge can correlate with human averages while collapsing the rating scale, compressing meaningful margins, or confidently separating systems that humans do not distinguish. Furthermore, a correlation-based workflow always returns a leaderboard, even when the human benchmark cannot support one. We propose a benchmark-conditional measurement framework for LLM-judge validation. Stage 1 audits the human benchmark as a reference ruler using a many-facet ordered Rasch-style model, estimating rater/item fit, conditional precision, and supported pairwise resolution. Stage 2 calibrates each judge as a linked measurement instrument with judge-specific ordinal thresholds. Stage 3 evaluates out-of-sample system-level fidelity using normalized signed-margin fidelity, false-separation diagnostics, empirical transfer intervals, and distributional EMD. On SummEval, HiTZ-BASSE, and HANNA, the framework yields four outcomes: selection, warning, refusal, and abstention, depending on the ruler and judge pool. Calibrated predictions improve observable human-score distribution EMD in 111/135 judge–dimension cases, while the remaining failures are concentrated in the regions flagged by the ruler or judge-instrument audits. Together, these results instantiate benchmark-conditional LLM-judge validation as a protocol for deciding when judge-based claims are warranted, uncertain, or unsupported, addressing a central blind spot of correlation-based judge evaluation\footnote{Code is available at: https://github.com/adriangh-ai/TheRulerAndTheJudge}.
\end{abstract}

\section{Introduction}

LLM judges are increasingly used to evaluate open-ended generative
systems, especially when human evaluation is costly or slow. Their
adoption is usually licensed by an empirical validation step: the judge
is compared against human judgments, and sufficiently high aggregate
alignment is taken as evidence that it can stand in for humans on the
task at hand. The exact statistic varies--accuracy, agreement,
Cohen's $\kappa$, Spearman correlation, or leaderboard-rank
agreement---but the validation structure is similar: a scalar summary of
human-judge alignment is used to justify downstream use. This logic
underlies widely used LLM-as-a-judge benchmarks and meta-evaluations,
including MT-Bench and Chatbot Arena \citep{zheng_judging_2023},
JudgeBench \citep{tan_judgebench_2025,bavaresco_llms_2025}, and
ensemble approaches such as PoLL \citep{verga_replacing_2024}. %
In our synthetic stress test, eight of nine constructed judges retain raw system-level correlation $\geq 0.875$, yet a false-confidence judge still separates every human-unsupported pair (FSR $= 1.000$).

The issue is structural rather than benchmark-specific. A scalar alignment score can certify a judge as useful for ranking while remaining agnostic about whether the benchmark supports the intended comparison, whether the judge uses the ordinal scale coherently, or whether it introduces distinctions in regions where human evidence is weak. Correlation-based workflows also necessarily return a leaderboard: they lack a mechanism to conclude that the benchmark itself cannot support the requested comparison. As a result, downstream studies may report model improvements, pairwise wins, or human-substitution claims that exceed the resolving power of the underlying human benchmark.
LLM-as-a-judge validation should therefore not ask only which judge correlates best with humans; it should ask which evaluative claims the human benchmark and the judge jointly warrant.
We therefore reframe LLM-judge meta-evaluation as a
benchmark-conditional measurement problem. 
The framework separates
three questions that aggregate agreement conflates: (Q1) does the human
benchmark provide a usable reference ruler at the granularity required
by the intended downstream claim; (Q2) does the LLM judge behave as a
coherent instrument when calibrated on that ruler; and (Q3) can the
judge recover human-linked measurements for unseen systems. Q1 is
independent of any LLM judge, Q2 depends on the judge but not on
out-of-sample prediction, and Q3 is explicitly predictive and
conditional on the first two. 
This structure permits four outputs: \emph{select} a judge, \emph{warn} for restricted claims, \emph{refuse} or \emph{abstain} when %
benchmark or judge pool cannot sustain the leaderboard.

We contribute: (i) a three-stage benchmark-conditional framework for %
auditing 
the human benchmark as a ruler, %
calibrating 
LLM judges as linked
measurement instruments, and 
evaluating 
out-of-sample system measurement;
(ii) normalized Signed-Margin Fidelity (nSMF), a posterior-predictive
pairwise metric %
that decomposes
into separation-strength and
certainty-weighted directional components; and (iii) empirical
validation on SummEval \citep{Fabbrietal2021}, HiTZ-BASSE \citep{barnes2025summarizationmetricsspanishbasque}, and HANNA \citep{chhun-etal-2022-human} across nine open-weight judges per
dimension. 
Implemented with a 
Rasch-style many-facet ordered-logistic model,
judge-specific %
thresholds, and draw-based marginalisation of
human-anchor uncertainty, 
our framework exposes 
the benchmark assumptions, measurement limits, and judge failure modes that determine whether leaderboard, pairwise-win, or human-substitution claims are warranted, restricted, or unsupported.

\section{Related Work}
\label{sec:related-work}

LLM-as-judge systems are commonly validated by comparing judge outputs
against human judgments using an aggregate alignment statistic: accuracy,
agreement, Cohen's $\kappa$, Spearman or Kendall correlation, or induced
rank agreement. MT-Bench and Chatbot Arena established the now-standard
practice of comparing LLM judge preferences against human preferences,
reporting that strong judges such as GPT-4 can reach human-level agreement
in that setting~\citep{zheng_judging_2023}. Subsequent work has extended
this validation logic to panels of judges~\citep{verga_replacing_2024},
fine-tuned or debiased judges~\citep{zhu_judgelm_2025,
yang2026any}, and large-scale judge benchmarks and surveys
\citep{bavaresco_llms_2025,tan_judgebench_2025,li_generation_2025}.
These studies have made LLM judges more reproducible, scalable, and
bias-aware, but their validation targets are still usually aggregate
human--judge alignment. We instead ask whether the benchmark supports the claim being made and whether the judge behaves as a coherent instrument on that benchmark.

Recent work 
reveals
aggregate agreement can be misleading under human
uncertainty, label variation, or rating indeterminacy
\citep{baan_interpreting_2024,elangovan_beyond_2025,
guerdan2025validatingllmasajudgesystemsrating}, motivating distributional methods that align with human rating distributions
\citep{chen2026distributional}. 
Psychometric methods similarly audit
whether benchmarks support the claims made from them: recent work uses
measurement-theoretic signals to flag invalid items
\citep{truong2026fantastic} or analyzes benchmark separability
\citep{zhou_lost_2025}. We adapt many-facet Rasch models, standard in
rater-mediated assessment for separating item difficulty and rater severity
\citep{eckes_many-facet_2009,myford_detecting_2003,uto_bayesian_2023}, to
LLM-judge selection: the human benchmark is audited as a ruler, judges are
calibrated as linked instruments, and held-out system measurement is
evaluated %
conditional on those gates.

\section{Method}
\label{sec:method}
Correlation-based evaluation always returns a leaderboard; our question is whether that leaderboard is warranted.
The framework evaluates LLM judges as benchmark-conditional %
instruments by separating three questions %
aggregate agreement conflates: does the human benchmark provide a usable ruler, does the judge behave coherently on that ruler, and does the judge recover human-linked measurements for unseen systems?

We consider systems $s\in\{1,\ldots,S\}$, items $i\in\{1,\ldots,I\}$, human raters $j\in\{1,\ldots,J\}$, LLM judges $m\in\{1,\ldots,M\}$, and ordinal ratings on a $K$-category scale. 
In this paper, a \emph{system} means an evaluated generation
configuration, not necessarily a distinct base model. A configuration
includes the model or source type together with any intervention that
changes its outputs, such as prompting strategy,
fine-tuning, or human-summary source. This convention matches the
decision problem: if two configurations produce different summaries and
would occupy different leaderboard entries, they are treated as distinct
systems.
Each rubric dimension is analyzed independently, so we suppress the dimension index. Let $y^H_{sij}$ denote a human rating and $y^L_{sim}$ an LLM-judge rating for the same system--item pair. The unit of generalization is the system: a judge is useful only if, after calibration on previously seen systems, it can recover the human-linked measurement of a new system.

\subsection{Stage 1: auditing the human ruler}

Stage~1 asks what claims the human benchmark can support before any
LLM judge is evaluated. For each dimension, we fit a many-facet ordered
Rasch-style model to the human ratings:
\begin{equation}
y^H_{sij}\sim
\mathrm{OrderedLogistic}
(\theta^H_s-\beta^H_i-\rho^H_j,\mathbf c^H),
\label{eq:human-mfrm}
\end{equation}
where $\theta^H_s$ is the latent system location, $\beta^H_i$ item
difficulty, $\rho^H_j$ human-rater severity, and $\mathbf c^H$ the
ordered response thresholds. Item and rater facets are zero-sum
constrained for identification. Cutpoints are initialized from Krippendorff-derived empirical ordinal geometry of the human labels \citep{benito-santos_beyond_2025} and then weakly regularized; details are in Appendix~\ref{app:krippendorff-cutpoints}.

The Stage~1 audit returns three diagnostics. First, item and rater infit/outfit mean-square statistics (MNSQ) assess whether the ratings behave coherently under the additive
measurement structure. Second, benchmark information gives a conditional
standard error of measurement, summarized over the occupied ruler region $R$---the central 80\% of fitted human
system locations---as $\mathrm{CSEM}^{80}=\sup_{\theta\in R}\mathrm{CSEM}(\theta)$(Appendix~\ref{app:benchmark-information}).
We convert this to an approximate pairwise distinguishability threshold
$\Delta^{95}\approx1.96\sqrt{2}\,\mathrm{CSEM}^{80}$; small
$\Delta^{95}$ relative to the empirical system spread supports
fine-grained comparisons, while large values imply only coarse
distinctions. Third, supported resolution measures the fraction of system
pairs whose posterior ordering is reliable:
\[
\mathrm{SR}(\tau_H)
=
\binom{S}{2}^{-1}
\sum_{a<b}
\mathbb I\!\left[
\left|2P(\theta^H_a>\theta^H_b\mid D_H)-1\right|\ge\tau_H
\right].
\]
Together, fit, precision, and supported resolution determine whether a
dimension supports selection, only warned/coarse use, or refusal.

\subsection{Stage 2: calibrating judges as linked instruments}

Stage~2 asks whether each LLM judge behaves coherently 
on the human ruler. Conditioning on the Stage~1 human scale, 
judge $m$ receives its own ordered response thresholds $\mathbf c^L_m$, which describe how it partitions 
the shared human-linked continuum into ordinal categories. Global shifts correspond to harshness or leniency; threshold spacing captures category-use compression or expansion. We use ordered priors centered on the human thresholds, allowing judges to differ in scale use while remaining linked to the human ruler.

The latent predictor for a system--item pair is $\eta^H_{si}=\theta^H_s-\beta^H_i$. Since $\eta^H_{si}$ is estimated rather than observed, the main Stage~2 likelihood marginalizes over posterior anchor draws from Stage~1:
\begin{equation}
p(y^L_{sim}=k\mid D_H,\mathbf c^L_m)
=
\mathbb E_{\eta^H_{si}\sim p(\eta^H_{si}\mid D_H)}
\left[
p_{\mathrm{ord}}\!\left(k\mid \eta^H_{si},\mathbf c^L_m\right)
\right].
\label{eq:judge-anchor-marginal}
\end{equation}

All reported experiments use deterministic ordinal judge scores. We encode them as one-hot vectors in the likelihood, which is mathematically equivalent to the standard hard-label ordered-logistic likelihood. The same formulation would also admit repeated judge samples as empirical soft labels.

Stage~2 returns judge-level and item-level fit diagnostics, together with threshold geometry. These diagnostics do not measure predictive usefulness; they ask whether the judge is a coherent instrument on the human-linked scale.

\subsection{Stage 3: evaluating held-out system measurement}

Stage~3 evaluates whether a calibrated judge can recover the human-linked
measurement of unseen systems. For each held-out system $s^\star$, we refit Stages~1--2 on all other systems and derive two fold-specific
posteriors: a judge-based posterior from the held-out judge ratings and a
human-reference posterior from the held-out human ratings. Fold-specific rulers are affinely linked to the
full-data human scale using overlap systems.

Our primary Stage~3 target is \emph{instrument-conditional utility}: how much uncertainty remains about the held-out system after conditioning on the fold-specific calibrated ruler and judge response function. Thus, the main estimator is an empirical-Bayes grid posterior over $\theta_{s^\star}$, conditioning on posterior mean nuisance parameters. For judge $m$,
\begin{equation}
p_m(\theta_{s^\star}\mid D^m_{s^\star})
\propto
p_0(\theta_{s^\star})
\prod_i
p_{\mathrm{ord}}
\left(
y^L_{s^\star i m}
\mid
\theta_{s^\star}-\widehat{\beta}^{H}_i,
\widehat{\mathbf c}^{L}_m
\right).
\label{eq:judge-heldout-posterior}
\end{equation}
The human-reference posterior is computed analogously:
\[
p_H(\theta_{s^\star}\mid D^H_{s^\star})
\propto
p_0(\theta_{s^\star})
\prod_{i,j}
p_{\mathrm{ord}}
\left(
y^H_{s^\star i j}
\mid
\theta_{s^\star}-\widehat{\beta}^{H}_i-\widehat{\rho}^{H}_j,
\widehat{\mathbf c}^{H}
\right).
\]
These posteriors propagate uncertainty over the held-out system location, but condition on the calibrated measurement apparatus. We therefore interpret posterior standard deviations as conditional uncertainty, and use residual transfer intervals below to assess empirical out-of-fold error. %

\paragraph{Signed-margin fidelity.}
Rank correlation asks whether systems are ordered similarly. For judge selection,  
we also evaluate whether the
judge preserves the strength and direction of human-supported comparisons. We evaluate this in posterior \emph{predictive} pairwise space. For each pair $(a,b)$, define
\[
g^H_{ab}=\mathbb E_{\pi^H_a,\pi^H_b}[\sigma(\theta^H_a-\theta^H_b)],
\qquad
g^m_{ab}=\mathbb E_{\pi^m_a,\pi^m_b}[\sigma(\theta^m_a-\theta^m_b)].
\]
Unlike posterior dominance probabilities, these predictive probabilities target the pairwise preference structure implied by the latent ruler rather than the finite-sample sharpness of the posterior itself. With signed margins $\delta^H_{ab}=2g^H_{ab}-1$ and $\delta^m_{ab}=2g^m_{ab}-1$, normalized signed-margin fidelity is
\begin{equation}
\mathrm{nSMF}_m
=
1-
\frac{
\sum_{a<b}(\delta^m_{ab}-\delta^H_{ab})^2
}{
\sum_{a<b}(\delta^H_{ab})^2
}.
\label{eq:nsmf}
\end{equation}
Thus $\mathrm{nSMF}=1$ is perfect agreement, $\mathrm{nSMF}=0$ matches the no-preference baseline, and negative values are worse than that baseline. The no-preference baseline makes nSMF an \(R^2\)-like measure of how much
human pairwise-margin structure is recovered relative to predicting no
preference for every pair.

\paragraph{Failure-mode decomposition.}
nSMF is useful for selection, but its main advantage is diagnostic. Write $\delta=c\,s$, where $c=|\delta|$ is separation strength and $s=\mathrm{sign}(\delta)$ is direction. Then, pairwise squared error decomposes as
\begin{equation}
(\delta^m-\delta^H)^2
=
(c^m-c^H)^2
+
2c^mc^H(1-s^ms^H).
\label{eq:nsmf-decomposition}
\end{equation}
The first term captures separation-strength mismatch: compression, expansion, or failure to recover human decisiveness. The second captures certainty-weighted directional disagreement: directional errors matter most when both judge and human strongly separate the pair. We report the normalized sums as $L_{\mathrm{mag}}$ and $L_{\mathrm{dir}}$, giving $\mathrm{nSMF}=1-L_{\mathrm{mag}}-L_{\mathrm{dir}}$.

\paragraph{Support, transfer intervals, and distributional fidelity.}
nSMF evaluates fidelity to the human comparison geometry using posterior
predictive pairwise probabilities $g_{ab}$.
Support-aware diagnostics instead use posterior mid-dominance probabilities,
$p^q_{ab}=\Pr(\theta^q_a>\theta^q_b)
+\tfrac12\Pr(\theta^q_a=\theta^q_b)$, for $q\in\{H,m\}$.
These quantify support for a directional distinction under finite-sample
uncertainty.

We use mid-dominance for supported resolution and false
separation rate (FSR): the fraction of human-unsupported pairs,
$|2p^H_{ab}-1|<\tau_H$, for which the judge asserts high-confidence
separation, $|2p^m_{ab}-1|\ge\tau_L$.
Thus, $g_{ab}$ measures comparison geometry, while $p_{ab}$ measures
supportability.

For uncertainty-aware use, we report residual-calibrated transfer intervals
from LOOCV errors between judge-based and human-reference system locations.
These intervals summarize empirical transfer error on the human-linked scale;
because folds are dependent and $S$ is small, they are descriptive diagnostics
rather than conformal guarantees. Finally, for distributional substitution, we
map judge posteriors through the human response model and compare predicted
human score distributions against empirical human histograms using ordinal EMD
with fold-specific human-cutpoint distances as the ground cost.

\subsection{Decision protocol}

The framework deliberately avoids a universal judge score. 
Judge selection is conditional on the downstream claim and the
benchmark's supported resolution. %
Stage~1 limits claim granularity; Stage~2 excludes judges failing
the fit gate. Among admissible judges, rank-only selection
maximizes calibrated Spearman, pairwise fidelity maximizes nSMF,
and risk-sensitive selection adds the constraint
$\mathrm{FSR}\le\gamma$. Distributional substitution minimizes
calibrated ordinal EMD; transfer intervals remain post-selection
diagnostics. An unacceptable ruler or no admissible judge yields
\textsc{Refuse}; if admissible judges remain but none meets the
Stage~3 requirement, the protocol returns \textsc{Abstain}.
Otherwise, it selects the best eligible judge, with
\textsc{Warn} restricting claims for coarse-usable or blunt rulers.
Appendices~\ref{app:operational-flowchart} and~\ref{app:sensitivity}
provide the decision flowchart and threshold sensitivity.

\section{Experimental Setup}
\label{sec:experimental-setup}

We %
require 
disaggregated human ratings: system, item, rater,
dimension, and ordinal score. This is substantive rather than
implementational: benchmark resolution, rater severity, item difficulty,
threshold geometry, and posterior pairwise support are not identifiable
from aggregate scores alone.

We evaluate three $K=5$ benchmarks spanning summarization and story generation. 
SummEval contains 17 systems, 100 items, three expert raters, and four
dimensions: coherence, consistency, fluency, and relevance, yielding
$\binom{17}{2}=136$ system pairs per dimension. HiTZ-BASSE contains 24
evaluated generation configurations, 45 items, three raters, and five
dimensions: 5W1H, coherence, consistency, fluency, and relevance, yielding
$\binom{24}{2}=276$ pairs per dimension. We treat each distinct
source/prompt configuration as a system because it would occupy a distinct
leaderboard entry; dataset details are in Appendix~\ref{app:hitz-basse-system-definition}.
Beyond summarization, HANNA contains fictional stories generated by 11 systems from 96 diverse, open-ended writing prompts. Its six dimensions are coherence, complexity, empathy, engagement, relevance, and surprise, yielding $\binom{11}{2}=55$ system pairs per dimension. Each story receives three human ratings from a pool of 22 raters.
We evaluate nine open-weight or open-access judge configurations spanning
GPT-OSS, DeepSeek, Qwen, Llama, and Gemma families. Full model identifiers
and prompts are reported in Appendix~\ref{app:judge-models}.

Before evaluating real judges, we construct synthetic judges from SummEval
coherence, a strong Stage~1 ruler with low
$\Delta^{95}/\mathrm{Spread}_{80}$ and high supported resolution. The
perturbations test scale use, item coherence, margin compression,
unsupported over-separation, false confidence on close pairs, and supported
direction flips. All synthetic judges are passed through the same Stage~2
and Stage~3 pipeline as real judges; full perturbation definitions are in
Appendix~\ref{app:synthetic}.

Stage~1 fits the human ruler and reports fit,
precision, and supported resolution at $\tau_H=0.8$. Stage~2 calibrates
each judge with draw-based marginalization over 200 Stage~1 anchor draws.
We use MNSQ $[0.5,1.5]$ as an operational diagnostic range and report
threshold sensitivity in Appendix \ref{app:sensitivity}. Stage~3 evaluates held-out system
measurement with LOOCV: for each held-out system, Stages~1--2 are refit on
the remaining systems, and judge-based and human-reference posteriors are
computed from the held-out ratings. Fold-specific rulers are affinely
linked to the full-data human scale. Implementation details, priors, sampling settings, and grid computations are
reported in Appendix~\ref{app:implementation-details}.

\section{Results}

\subsection{Synthetic judges: high correlation is not a validity certificate}
\label{sec:synthetic-results}

We first validate our diagnostics using synthetic judges derived from SummEval coherence, a strong human ruler where correlation-based evaluation should theoretically succeed (low $\Delta^{95}/\mathrm{Spread}_{80}$, high supported resolution). We design controlled perturbations (Table~\ref{tab:synthetic-judges}) as unit tests for different validity claims: scale use, item coherence, margin preservation, and directional fidelity. As a baseline, an empirical identity judge establishes near-perfect alignment with the human ruler (raw $\rho=0.980$, $\mathrm{nSMF}=0.983$). 

Perturbations preserving system-level geometry—like lenient shifts and category collapses—retain high fidelity ($\mathrm{nSMF}=0.959$) because nSMF targets pairwise geometry rather than general scale use. Conversely, within-system permutations preserve score multisets and rankings ($\rho=0.980, \mathrm{nSMF}=0.987$), but collapse item-level Spearman to $0.310$. Stage~2 reflects this local misfit ($14\%$ of items with outfit MNSQ $>1.5$), confirming that item coherence is monitored via instrument diagnostics rather than nSMF.

The matched-correlation pathologies expose the limitation of correlation-based validation more directly. A false-confidence judge retains high raw system-level correlation ($\rho=0.912$) and latent Spearman ($\rho_\theta=0.939$), but fabricates confident distinctions exactly where the human ruler is uncertain: $\mathrm{FSR}=1.000$ and $\mathrm{nSMF}=0.412$. Over-separation similarly maintains $\rho=0.934$ while producing $\mathrm{FSR}=0.471$. Compression fails in the opposite way: it has no false separations but loses supported human distinctions, yielding $\mathrm{nSMF}=0.309$.

The supported-pair direction flip provides the complementary positive control for the directional component, reversing a high-confidence human-supported system contrast. 
The error appears in the intended diagnostic channel: $\mathrm{nSMF}=-0.365$, driven primarily by directional loss ($L_{\mathrm{dir}}=1.165$, compared with $L_{\mathrm{mag}}=0.199$), while FSR is comparatively low ($\mathrm{FSR}=0.235$).

\begin{table}[ht]
\centering
\small
\setlength{\tabcolsep}{2.7pt}
\caption{
Synthetic judge stress test on SummEval coherence. Raw $\rho$, $\theta\rho$,
and item $\rho$ denote raw system-level, latent-system, and raw item-level
Spearman, respectively. nSMF decomposes into separation-strength
($L_{\mathrm{mag}}$) and directional ($L_{\mathrm{dir}}$) losses; FSR is false
separation rate. I. Outfit is the percentage of items with Stage~2 outfit
MNSQ $>1.5$.
}
\label{tab:synthetic-judges}
\begin{tabular}{lrrrrrrrr}
\toprule
\textbf{Synthetic judge}
& \textbf{Raw $\rho$}
& $\boldsymbol{\theta\rho}$
& \textbf{Item $\rho$}
& \textbf{nSMF$\uparrow$}
& $\mathbf{L_{\mathrm{mag}}\downarrow}$
& $\mathbf{L_{\mathrm{dir}}\downarrow}$
& \textbf{FSR$\downarrow$}
& \textbf{I. Outfit$>1.5$} \\
\midrule
Empirical identity
& 0.980 & 0.975 & 0.965 & 0.983 & 0.015 & 0.002 & 0.118 & 4\% \\
Lenient shift
& 0.966 & 0.949 & 0.915 & 0.959 & 0.035 & 0.006 & 0.059 & 3\% \\
3-level collapse
& 0.961 & 0.949 & 0.913 & 0.959 & 0.035 & 0.006 & 0.059 & 0\% \\
Within-system item permutation
& 0.980 & 0.978 & 0.310 & 0.987 & 0.010 & 0.002 & 0.118 & 14\% \\
Random noise control
& 0.975 & 0.956 & 0.756 & 0.961 & 0.034 & 0.005 & 0.353 & 10\% \\
Compression
& 0.875 & 0.765 & 0.642 & 0.309 & 0.646 & 0.045 & 0.000 & 34\% \\
Over-separation
& 0.934 & 0.934 & 0.590 & 0.725 & 0.225 & 0.050 & 0.471 & 5\% \\
False confidence on close pairs
& 0.912 & 0.939 & 0.610 & 0.412 & 0.540 & 0.048 & 1.000 & 1\% \\
Supported-pair direction flip
& 0.391 & 0.355 & 0.731 & -0.365 & 0.199 & 1.165 & 0.235 & 25\% \\
\bottomrule
\end{tabular}
\end{table}

The decomposition of nSMF further clarifies the failure modes. Compression fails mainly by magnitude: it recovers a weakened version of the human ordering but collapses supported margins, yielding $L_{\mathrm{mag}}=0.646$. False confidence also fails mainly by magnitude, but in the opposite direction: it expands unsupported differences, producing $\mathrm{FSR}=1.000$. Over-separation is intermediate, retaining more of the human geometry but still inventing unsupported distinctions in half of the human-uncertain comparisons. Thus, the same raw-correlation range, approximately $0.91$--$0.93$, contains materially different measurement failures.

\subsection{Ruler and instrument gates prevent unsupported judge leaderboards}

The synthetic stress tests show why aggregate alignment is insufficient. We next ask whether the staged logic matters for real LLM judges. Table~\ref{tab:stage-gates} summarizes the result across the three benchmarks. The important pattern is not that every gate perfectly predicts every downstream metric, but that the gates change what kind of conclusion the leaderboard is allowed to support.

SummEval is the positive-control case. None of its four dimensions fails Stage~1, but the benchmark does not support all claims equally. Coherence and relevance are fine-grained rulers, with $\Delta^{95}/\mathrm{Spread}_{80}=0.110$ and $0.157$, and supported resolution of $87.5\%$ and $88.2\%$. Fluency and consistency remain usable but coarser, with ratios of $0.295$ and $0.333$ and supported resolution of $75.0\%$ and $79.4\%$. Human-rater fit is productive across dimensions, but item diagnostics reveal rigidity in the coarser dimensions: $33\%$ of fluency items and $61\%$ of consistency items have outfit MNSQ below $0.5$. Thus, SummEval does not require refusal, but it does require claim calibration: coherence and relevance support finer comparisons than fluency and consistency.

Stage~2 adds a separate judge-instrument gate. All nine judges pass the outfit criterion on SummEval coherence and relevance, but only five pass on fluency and seven on consistency. This matters downstream. In fluency, Stage~2 outfit is strongly associated with lower Stage~3 nSMF ($\rho=-0.80$), wider transfer intervals ($\rho=0.67$), and higher direction loss ($\rho=0.80$). Conversely, consistency shows why Stage~2 is not reducible to Stage~3: \texttt{gemma-3-4b-it} achieves the highest nSMF ($0.855$), but has Stage~2 outfit $1.740$. Despite its high nSMF, the judge fails the declared Stage~2 gate: the judge recovers a coarse ordering, yet its observation-level behavior is too noisy for unqualified use.

HiTZ-BASSE provides the stronger stress test. 5W1H is the cleanest selection case: Stage~1 places it in the fine-grained band, seven of nine judges pass Stage~2, and eight of nine obtain positive nSMF. Fluency is the opposite case: in Stage~1 it falls within the ruler unacceptable band ($\Delta^{95}/\mathrm{Spread}_{80}=1.118$, supported resolution $48.6\%$), and Stage~3 confirms the gate, with all nine judges below the no-preference baseline. A correlation-only workflow would still rank judges on this dimension; the staged protocol refuses judge selection because the benchmark does not support the requested configuration-level comparison.

The intermediate HiTZ-BASSE dimensions show why the gates cannot be collapsed. Coherence passes Stage~1 as a fine-grained ruler, yet every judge fails Stage~2; Stage~3 accordingly yields only a conditional winner, with median nSMF $0.042$. Relevance and consistency are weaker: relevance is coarse but usable, consistency is blunt, and both have all judges flagged by Stage~2. These are not contradictions. They show that a benchmark can support comparison while the available judge pool does not, and that a blunt ruler can support only exploratory or coarse-grained claims.

HANNA's ruler is
fine-grained for complexity and engagement, and coarse but usable
for the other four dimensions. All nine judges pass Stage~2,
yet only six to nine per dimension achieve positive nSMF.
Instrument fit therefore does not ensure preservation of the
human comparison geometry.

\begin{table}[ht]
\centering
\small
\setlength{\tabcolsep}{3.5pt}
\caption{
Cross-dataset staged audit. SR is supported resolution at $\tau_H=0.8$.
Stage~2 pass counts judges with infit/outfit in $[0.5,1.5]$; positive nSMF
counts judges above the no-preference baseline.
}
\label{tab:stage-gates}
\begin{tabular}{llccccc}
\toprule
\textbf{Dataset}
& \textbf{Dimension}
& \textbf{Stage~1}
& $\boldsymbol{\Delta^{95}/\mathrm{Spread}_{80}}$
& \textbf{SR}
& \textbf{Stage~2 pass}
& \textbf{Positive nSMF} \\
\midrule
SummEval & coherence   & fine-grained     & 0.110 & 0.875 & 9/9 & 9/9 \\
SummEval & relevance   & fine-grained     & 0.157 & 0.882 & 9/9 & 9/9 \\
SummEval & fluency     & coarse usable    & 0.295 & 0.750 & 5/9 & 5/9 \\
SummEval & consistency & coarse usable    & 0.333 & 0.794 & 7/9 & 9/9 \\
\midrule
HiTZ-BASSE & 5W1H        & fine-grained    & 0.243 & 0.833 & 7/9 & 8/9 \\
HiTZ-BASSE & coherence   & fine-grained    & 0.167 & 0.819 & 0/9 & 5/9 \\
HiTZ-BASSE & relevance   & coarse usable   & 0.329 & 0.757 & 0/9 & 1/9 \\
HiTZ-BASSE & consistency & blunt           & 0.616 & 0.594 & 0/9 & 3/9 \\
HiTZ-BASSE & fluency     & unacceptable    & 1.118 & 0.486 & 3/9 & 0/9 \\
\midrule
HANNA & empathy & coarse usable & 0.339 & 0.855 & 9/9 & 8/9 \\
HANNA & engagement & fine-grained & 0.243 & 0.873 & 9/9 & 8/9 \\
HANNA & complexity & fine-grained & 0.167 & 0.873 & 9/9 & 9/9 \\
HANNA & surprise & coarse usable & 0.319 & 0.727 & 9/9 & 6/9 \\
HANNA & relevance & coarse usable & 0.332 & 0.764 & 9/9 & 8/9 \\
HANNA & coherence & coarse usable & 0.292 & 0.818 & 9/9 & 7/9 \\
\bottomrule
\end{tabular}
\end{table}

The staged protocol redefines judge validation outputs.
It can select a judge, warn that only restricted claims are warranted,
refuse the leaderboard, or abstain. This is the distinction aggregate
alignment lacks: it always returns a ranking, even when the benchmark
or judge pool does not justify one.

\subsection{Rank agreement and signed-margin fidelity answer different decision questions}

Having established which dimensions support selection, warning, or refusal, we next ask how judge choice changes under different downstream objectives. We do not treat nSMF as a universal replacement for rank correlation. Rank-only leaderboards ask whether a judge preserves the ordering of systems. Risk-sensitive evaluation asks whether the judge preserves supported pairwise comparisons without inventing unsupported separations.

\begin{figure}[htbp]
  \centering
  \includegraphics[width=1\linewidth]{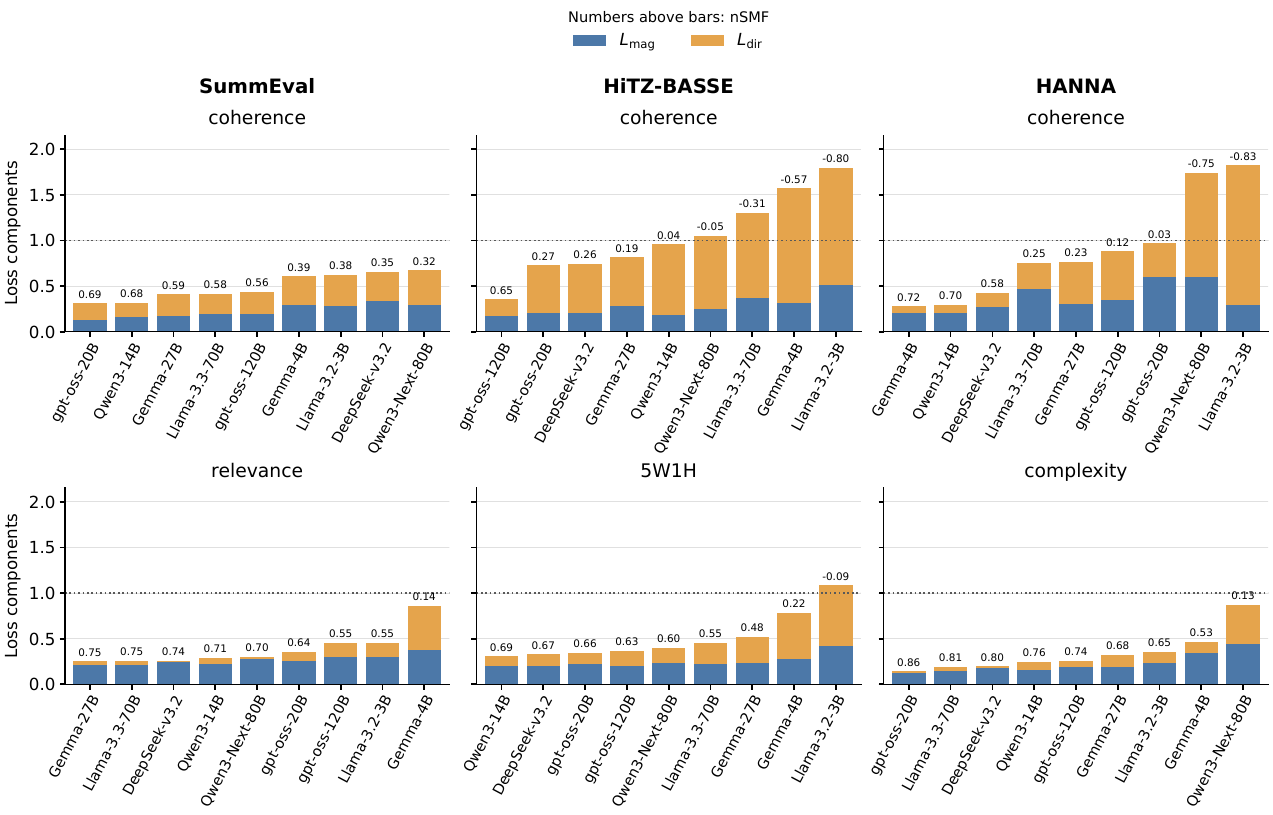}
\caption{
nSMF loss decomposition on representative dimensions. Bars show
separation-strength loss $L_{\mathrm{mag}}$ and directional loss
$L_{\mathrm{dir}}$; values above bars report nSMF. Judges are ordered by nSMF.
The dashed line marks total loss $=1$ ($\mathrm{nSMF}=0$).
}
  \label{fig:nsmf-loss-decomposition}
\end{figure}

Figure~\ref{fig:nsmf-loss-decomposition} decomposes nSMF across six representative dimensions, revealing that failure modes are dimension-specific. While SummEval coherence shows gradual degradation, SummEval relevance and HiTZ-BASSE 5W1H vary primarily in separation-strength loss, reflecting inconsistent decisiveness in reproducing human distinctions. Conversely, HiTZ-BASSE coherence---which passed Stage~1 but was flagged at Stage~2---exhibits a harsher pattern: several judges fall below the no-preference baseline with dominant directional losses. This confirms the Stage~2 audit, which had already identified the entire judge pool as noisy for that dimension. HANNA shows that substantial differences remain even when all
judges pass Stage~2. On coherence, separation-strength loss
varies markedly across judges: GPT-OSS-20B incurs
$L_{\mathrm{mag}}=0.599$, compared with $0.119$ on complexity. The two judges below the no-preference
baseline incur predominantly directional loss, whereas all
judges achieve positive nSMF on complexity. Instrument
admissibility therefore leaves substantial, dimension-specific
differences for Stage~3 to resolve.

\begin{table}[ht]
\centering
\small
\setlength{\tabcolsep}{3.0pt}
\caption{
Stage~3 choices; final selection requires Stage~1/2 admissibility.
Rank/pairwise maximize Spearman/nSMF; risk-sensitive maximizes
nSMF with $\mathrm{FSR}\le0.30$, if feasible.
$W_\theta$: raw transfer width (coverage).
$^\dagger$HiTZ-BASSE coherence passes Stage~1; all judges fail
Stage~2 (diagnostic only).
}
\label{tab:stage3-decision-summary}
\begin{tabular}{ll l l rrr c}
\toprule
\textbf{Dataset}
& \textbf{Dim.}
& \textbf{Target}
& \textbf{Selected judge}
& $\boldsymbol{\theta\rho}$
& \textbf{nSMF$\uparrow$}
& \textbf{FSR$\downarrow$}
& $\boldsymbol{W_{\theta}}\downarrow$ \\
\midrule
SummEval
& coherence
& Rank-only
& Qwen3-14B
& 0.836 & 0.684 & 0.412 & 3.85 (0.94) \\
&
& Pairwise / risk-sensitive
& GPT-OSS-20B
& 0.775 & 0.689 & 0.118 & 4.04 (1.00) \\
\midrule
SummEval
& relevance
& Rank-only
& DeepSeek-v3.2
& 0.936 & 0.739 & 0.375 & 3.57 (1.00) \\
&
& Pairwise fidelity
& Gemma-3-27B
& 0.887 & 0.746 & 0.375 & 3.77 (1.00) \\
\midrule
HiTZ-BASSE
& coherence
& Rank-only / pairwise $^\dagger$
& GPT-OSS-120B
& 0.780 & 0.646 & 0.400 & 9.50 (1.00) \\
&
& Risk-sensitive $^\dagger$
& DeepSeek-v3.2
& 0.566 & 0.258 & 0.300 & 19.44 (1.00) \\
\midrule
HiTZ-BASSE
& 5W1H
& Rank-only / pairwise
& Qwen3-14B
& 0.862 & 0.694 & 0.488 & 8.62 (1.00) \\
&
& Risk-sensitive
& GPT-OSS-20B
& 0.798 & 0.657 & 0.279 & 5.38 (1.00) \\
\midrule
HANNA
& coherence
& Rank-only
& Qwen3-14B
& 0.809 & 0.705 & 0.727 & 4.89 (1.00) \\
&
& Pairwise fidelity
& Gemma-4B
& 0.764 & 0.723 & 0.636 & 2.81 (1.00) \\
&
& Risk-sensitive
& DeepSeek-v3.2
& 0.800 & 0.576 & 0.182 & 7.10 (1.00) \\
\bottomrule
\end{tabular}
\end{table}

As Table~\ref{tab:stage3-decision-summary} shows, adding pairwise-risk constraints can change the selected judge (Appendix~\ref{app:decision-impact}). On SummEval coherence, the rank-only choice is \texttt{Qwen3-14B}, with Spearman $0.836$. A risk-sensitive choice instead favors \texttt{GPT-OSS-20B}: its nSMF is essentially tied with the rank winner's ($0.689$ versus $0.684$), but its false separation rate is much lower ($0.118$ versus $0.412$). On HiTZ-BASSE 5W1H, \texttt{Qwen3-14B} is both the Spearman and nSMF leader, yet its FSR remains high ($0.488$);  under an illustrative tolerance of $\mathrm{FSR}\le 0.30$, the safer choice becomes \texttt{GPT-OSS-20B}, with slightly lower nSMF ($0.657$) but acceptable FSR ($0.279$). HANNA coherence separates the three objectives more clearly:
rank agreement favors Qwen3-14B, pairwise fidelity favors
Gemma-3-4B, and the risk-sensitive policy favors DeepSeek-v3.2.
The latter sacrifices some fidelity relative to Gemma
(nSMF $0.576$ versus $0.723$) while reducing FSR from
$0.636$ to $0.182$. Because all judges pass Stage~2, these
choices reflect the downstream requirements rather than
instrument exclusions.

These cases clarify the role of nSMF. It is not a universal replacement for rank correlation. Spearman is appropriate for rank-only claims; nSMF is appropriate when pairwise margin geometry matters; and FSR is needed when unsupported separations are costly. The framework makes the downstream decision target explicit before selecting a judge.

\subsection{Distributional fidelity is a stricter target than pairwise system geometry}
\label{sec:distributional-results}

Beyond pairwise comparisons, we evaluate whether judges can substitute for item-level human score distributions. This stricter target maps judge-based posteriors through the human response model to compare predicted distributions against empirical histograms via ordinal EMD, baselined against raw judge scores. This test is distinct from nSMF: a judge may preserve pairwise geometry while failing on distributions, or reduce EMD while remaining unreliable for risk-sensitive decisions. Distributional fidelity is thus a separate downstream use case: human-score-distribution substitution.

\begin{table}[ht]
\centering
\small
\setlength{\tabcolsep}{4pt}
\caption{
Distributional fidelity of calibrated judge predictions. Raw EMD uses raw
judge scores; calibrated EMD maps judge posteriors through the human response
model. Lower is better; $\Delta$ is raw minus calibrated EMD.
}
\label{tab:distributional-emd}
\begin{tabular}{llcccc}
\toprule
\textbf{Dataset}
& \textbf{Dimension}
& \textbf{Improved}
& \textbf{Raw EMD $\downarrow$}
& \textbf{Calibrated EMD $\downarrow$}
& $\boldsymbol{\Delta}$ \\
\midrule
SummEval & coherence & 9/9 & 1.580 & 1.259 & 0.321 \\
SummEval & consistency & 6/9 & 0.419 & 0.271 & 0.148 \\
SummEval & fluency & 9/9 & 1.924 & 0.402 & 1.522 \\
SummEval & relevance & 9/9 & 2.149 & 1.297 & 0.853 \\
\midrule
HiTZ-BASSE & 5W1H & 7/9 & 1.875 & 1.622 & 0.252 \\
HiTZ-BASSE & coherence & 2/9 & 2.054 & 2.129 & -0.074 \\
HiTZ-BASSE & consistency & 2/9 & 1.165 & 1.045 & 0.120 \\
HiTZ-BASSE & fluency & 4/9 & 0.538 & 0.460 & 0.078 \\
HiTZ-BASSE & relevance & 9/9 & 1.970 & 1.817 & 0.153 \\
\midrule
HANNA & coherence & 9/9 & 2.765 & 1.456 & 1.308 \\
HANNA & complexity & 9/9 & 2.276 & 1.373 & 0.903 \\
HANNA & empathy & 9/9 & 2.492 & 1.337 & 1.155 \\
HANNA & engagement & 9/9 & 2.057 & 1.328 & 0.729 \\
HANNA & relevance & 9/9 & 1.710 & 1.096 & 0.614 \\
HANNA & surprise & 9/9 & 2.405 & 1.149 & 1.255 \\
\midrule
All & all dimensions & 111/135 & 1.825 & 1.203 & 0.623 \\
\bottomrule
\end{tabular}
\end{table}

Table~\ref{tab:distributional-emd} reports mean EMD before and after calibration. On SummEval, calibrated predictions improve over raw judge scores in 33 of 36 judge-dimension cases. The largest gains occur on fluency, where mean EMD drops from $1.924$ to $0.402$, and relevance, where it drops from $2.149$ to $1.297$. Coherence also improves for every judge, from $1.580$ to $1.259$ on average. Consistency is the weakest SummEval case, improving for six of nine judges, but the absolute calibrated EMD remains low.

HiTZ-BASSE is more mixed, which is consistent with the earlier gates. On 5W1H, the clearest HiTZ-BASSE selection case, calibrated predictions improve for seven of nine judges and reduce mean EMD from $1.875$ to $1.622$. Relevance improves for all judges, although the gain is modest. By contrast, HiTZ-BASSE coherence worsens on average, from $2.054$ to $2.129$, and improves for only two judges. This should not be read as an isolated failure of the EMD layer: Stage~2 had already flagged every HiTZ-BASSE coherence judge as a noisy instrument. The distributional result therefore reinforces the staged interpretation. A strong human ruler does not guarantee that the available LLM judges can substitute for human score distributions.

The contrast between HiTZ-BASSE relevance and coherence also illustrates why distributional fidelity is not interchangeable with pairwise fidelity. HiTZ-BASSE relevance improves in EMD for all judges despite poor nSMF behavior, while HiTZ-BASSE coherence has some usable pairwise behavior for the best judge but poor distributional calibration overall. nSMF asks whether a judge recovers human-linked system comparison geometry; EMD asks whether it predicts the human score distribution. A judge may be acceptable for one downstream use and not the other.

HANNA shows consistent distributional gains: calibration reduces
EMD in all 54 judge--dimension cases, from 2.284 to 1.290 on
average. These gains coexist with the variation in nSMF noted
above, reinforcing the distinction between predicting human
rating distributions and preserving system-level comparison
geometry.

The calibrated response model reduces EMD in 111 of 135 judge-dimension cases, with a mean reduction from $1.825$ to $1.203$. This result provides an observable-space validation of the calibration layer, but also a caution: distributional substitution is a stricter claim than leaderboard construction. It should be made only when the benchmark ruler and judge instrument audits support it.

\section{Discussion and Conclusion}

The results do not show that correlation is useless. They show that correlation answers only one question: whether two score sequences, or two system rankings, are monotonically associated. This is a legitimate target for rank-only leaderboards, but it is not sufficient for all uses of LLM judges. A judge may correlate with human averages while altering scale use, failing item-level coherence, compressing human-supported margins, reversing supported directions, or fabricating separations where the human ruler is uncertain.

The staged framework separates these validity claims rather than collapsing them into a single score. Stage~1 asks whether the human benchmark can support the intended comparison. Stage~2 asks whether the judge behaves coherently as a linked instrument on that ruler. Stage~3 asks whether the judge recovers human-linked measurements for unseen systems. Within Stage~3, nSMF evaluates out-of-sample pairwise comparison geometry, FSR guards against overconfident unsupported separations, empirical intervals quantify transfer error, and EMD tests the stricter target of human-score-distribution substitution.

The practical consequence is that judge validation should begin with the downstream claim. For rank-only use, calibrated rank agreement may be an appropriate objective once the ruler and instrument gates pass. For risk-sensitive pairwise claims, signed-margin fidelity and false-separation diagnostics are required. For human-distribution substitution, distributional metrics are the relevant target. The framework's contribution is therefore not a universal replacement for correlation, but a protocol for deciding which judge-based claims are warranted, restricted, or unsupported.

\section{Limitations}

Our framework has five primary constraints. First, validation is
benchmark-relative: the ruler inherits any biases or misalignments in
the original annotation protocol. Second, it
requires disaggregated data (item/rater-level ratings); aggregate-only benchmarks cannot
support ruler audits or posterior support analysis. Extending it to directly elicited
pairwise preferences would require an adapted observation model and
corresponding diagnostics, which we leave to future work.
Third, we assume unidimensionality for each rubric; while Stage~1 can
flag model misfit, resolving multidimensionality would require richer
models and larger datasets. Fourth, thresholds for MNSQ and
false separation are operational rather than universal; we mitigate
this by treating them as use-case-specific gates and providing
sensitivity analyses (Appendix~\ref{app:sensitivity}).
Finally, small system counts in current benchmarks can make LOOCV and
judge differentiation unstable. However, this instability itself reinforces our core motivation: the need to audit benchmark resolution before committing to a judge-based leaderboard.

\begin{ack}
This work was supported by the Spanish Ministry of Science, Innovation and Universities through the ANNOTATE project (PID2024-156022OB-C31), funded by MICIU/AEI/10.13039/501100011033 and the European Social Fund Plus (ESF+). Additional support was provided by a research agreement between UNED and Red.es (C039/21-OT-AD2), by ERDF, EU (“A way of making Europe”), and by the project ISL: Intelligent Systems for Learning (GID2016-39), under the PID 25/26 call.

However, the views and opinions expressed are solely those of the authors and do not necessarily reflect those of the European Union or the European Commission. Neither the European Union nor the European Commission can be held responsible for them. The authors declare no competing interests.
\end{ack}

\bibliographystyle{plainnat}
\bibliography{custom}

\appendix
\section{Implementation details}
\label{app:implementation-details}

This appendix reports the implementation choices required to reproduce the
experiments. All experiments were run from the same three-stage pipeline:
Stage~1 fits the human ruler, Stage~2 calibrates each judge on that ruler, and
Stage~3 evaluates held-out system measurement under leave-one-system-out
cross-validation.

\paragraph{Software stack.}
The implementation is written in Python and uses \texttt{pandas} and
\texttt{numpy} for data manipulation, \texttt{PyMC} for Bayesian modeling,
\texttt{pymc.sampling.jax.sample\_numpyro\_nuts} for posterior sampling,
\texttt{JAX} and \texttt{PyTensor} as the computational backend,
\texttt{ArviZ} for posterior diagnostics, \texttt{scipy} for numerical
operations and rank correlations, \texttt{scikit-learn} for cross-validation
and robust affine linking. We configured PyTensor with \texttt{floatX=float32} and
\texttt{mode=JAX}. Random seeds were fixed to
42 for posterior sampling, cross-validation splits, and most stochastic
selection routines unless otherwise stated.

\paragraph{Input format and preprocessing.}
All ratings are represented as ordinal scores on a five-category scale
\(\{1,\ldots,5\}\). Internally, scores are converted to zero-based labels
\(\{0,\ldots,4\}\) for the ordered-logistic likelihood. The required fields are
\texttt{system\_id}, \texttt{item\_id}, \texttt{rater\_id},
\texttt{dimension}, and \texttt{score}. Human and LLM rows are distinguished
with the Boolean field \texttt{is\_llm}. The soft-label machinery can also consume
\texttt{score\_list} directly by converting repeated samples into empirical
class distributions.

Stage~2 data are encoded as soft-label targets \(q_{n,k}\). In the reported
experiments, all judge outputs are deterministic hard labels, so \(q_{n,k}\) is
one-hot and the observation weight is one. This is equivalent to the standard
categorical ordered-logistic likelihood. The implementation also supports empirical soft-label targets from repeated
judge samples. In the reported experiments, however, we use deterministic hard
scores; repeated-sample weighting is not part of the main results.

\paragraph{Latent grid.}
All held-out system posteriors and pairwise metrics are computed on a common
one-dimensional grid
\[
\theta \in [-8,8],
\qquad
|\mathcal G|=401.
\]
The same grid is used for judge-based and human-reference held-out posteriors.
Fold-specific posteriors are affinely linked back to the full-data human ruler
before pooling out-of-fold results.

\paragraph{Posterior sampling.}
All Bayesian models are sampled with PyMC's NumPyro-backed NUTS sampler using
vectorized chains. The
main executable configuration used four chains, target acceptance probability
\(0.99\), \(1000\) warmup draws, and \(2000\) post-warmup draws per chain.

\paragraph{Stage~1 human ruler.}
For each dataset and rubric dimension, we fit the human many-facet ordered
Rasch-style model
\[
y^H_{sij}
\sim
\mathrm{OrderedLogistic}
(\theta_s-\beta_i-\rho_j,\mathbf c^H).
\]
The system scale parameter, item scale parameter, and rater-severity scale
parameter use HalfNormal priors with scale \(0.5\). System locations are
parameterized as
\[
\theta_s = \sigma_\theta z_s,
\qquad
z_s\sim\mathcal N(0,1),
\qquad
\sigma_\theta\sim\mathrm{HalfNormal}(0.5).
\]
Item difficulties and human-rater severities use zero-sum parameterizations:
\[
\beta_i = \sigma_\beta z^\beta_i,
\qquad
z^\beta \sim \mathrm{ZeroSumNormal}(1),
\qquad
\sigma_\beta\sim\mathrm{HalfNormal}(0.5),
\]
\[
\rho_j = \sigma_\rho z^\rho_j,
\qquad
z^\rho \sim \mathrm{ZeroSumNormal}(1),
\qquad
\sigma_\rho\sim\mathrm{HalfNormal}(0.5).
\]
The ordered cutpoints \(\mathbf c^H\) are initialized from the empirical human
ordinal geometry and estimated with an ordered Normal prior centered at that
initialization:
\[
\mathbf c^H
\sim
\mathcal N(\mathbf c^{\mathrm{init}},3^2I)
\quad \text{with ordered support}.
\]
The prior is intentionally weak: the initialization supplies a sensible default
location and spacing for the ordinal thresholds, but the likelihood can move the
cutpoints substantially when the human response data support a different
category geometry. Thus, the Krippendorff-derived geometry acts as a
regularizing starting point rather than a fixed scale assumption.

Stage~1 reports rater and item infit/outfit MNSQ, benchmark information,
conditional standard error of measurement, and supported resolution. The
occupied ruler region is the central \(80\%\) of posterior mean human system
locations. We compute
\[
\mathrm{CSEM}^{80}
=
\sup_{\theta\in R_{80}}
\mathrm{CSEM}(\theta),
\qquad
\Delta^{95}
=
1.96\sqrt{2}\,\mathrm{CSEM}^{80}.
\]
Benchmark information is averaged per evaluated system rather than summed over
the entire dataset, so that CSEM corresponds to a typical evaluated system
under the empirical annotation design.

Supported resolution uses posterior dominance probabilities from the full
human posterior. For each pair \((a,b)\),
\[
\omega^H_{ab}
=
\left|2P(\theta_a>\theta_b\mid D_H)-1\right|.
\]
A pair is human-supported when \(\omega^H_{ab}\ge\tau_H\). Unless otherwise
stated, we use
\[
\tau_H=0.8.
\]
The operational Stage~1 resolution labels are based on
\(\Delta^{95}/\mathrm{Spread}_{80}\):
\[
\begin{array}{ll}
\le 0.25 & \text{fine-grained},\\
(0.25,0.50] & \text{coarse but usable},\\
(0.50,1.00] & \text{blunt},\\
>1.00 & \text{unacceptable}.
\end{array}
\]
These labels are reporting conventions for this study, not canonical Rasch
cutoffs.

\paragraph{Stage~2 judge calibration.}
Each judge is calibrated separately for each dataset and dimension. The
reported main model uses judge-specific ordered cutpoints and no explicit
judge-discrimination parameter. The human-linked anchor for each observation is
\[
\eta^H_{si} = \theta^H_s-\beta^H_i.
\]
To propagate Stage~1 anchor uncertainty, we marginalize over posterior draws of
\(\eta^H_{si}\). In the main configuration, we select \(200\) Stage~1 anchor
draws and compute the judge likelihood as
\[
p(y^L_{sim}=k\mid D_H,\mathbf c^L_m)
=
\frac{1}{M}
\sum_{r=1}^{M}
p_{\mathrm{ord}}
\left(
k\mid \eta^{H,(r)}_{si},\mathbf c^L_m
\right),
\qquad M=200.
\]
Anchor draws are selected with the \texttt{linspace} strategy in the main
script; the code also supports approximate medoid selection. A second set of
\(200\) selected anchor draws is used for Stage~2 fit diagnostics.

Judge cutpoints are initialized at the posterior mean human cutpoints and
estimated with ordered Normal priors:
\[
\mathbf c^L_m
\sim
\mathcal N(\mathbf c^H,2^2I)
\quad \text{with ordered support}.
\]
The main reported model sets \texttt{add\_alpha=False}. An optional sensitivity
model with judge-specific discrimination uses
\(\log\alpha_m\sim\mathcal N(0,0.35^2)\), but it is not used for the main
tables. A judge-by-item differential-item-functioning variant is also fit and
saved as an auxiliary diagnostic in the full-data audit, but the main Stage~2
fit statistics and Stage~3 selections use the parsimonious cutpoint-only judge
model.

Stage~2 judge and item fit are computed from the calibrated judge model using
posterior-averaged expected scores and variances. We use the conventional
operational MNSQ range \([0.5,1.5]\) to label fit as productive, overly rigid,
or noisy. These thresholds are decision diagnostics rather than universal
validity constants.

\paragraph{Stage~3 cross-validation.}
The unit of generalization is the evaluated system. Main results use
leave-one-system-out cross-validation. For a dataset with \(S\) systems, we run
\(S\) folds. In each fold, one system is held out, Stage~1 and Stage~2 are
refit on the remaining \(S-1\) systems, and the held-out system receives both a
judge-based posterior and a human-reference posterior. LOOCV splits are
implemented as \texttt{KFold(n\_splits=S, shuffle=True, random\_state=42)}.

For each held-out system \(s^\star\), the judge-based posterior is computed on
the latent grid as
\[
p_m(\theta_{s^\star}\mid D^m_{s^\star})
\propto
p_0(\theta_{s^\star})
\prod_i
p_{\mathrm{ord}}
\left(
y^L_{s^\star i m}
\mid
\theta_{s^\star}-\widehat{\beta}^H_i,
\widehat{\mathbf c}^L_m
\right),
\]
using a uniform grid prior \(p_0\). The human-reference posterior is computed
analogously using the held-out human ratings, the fold-specific human item
difficulties, human rater severities, and human cutpoints:
\[
p_H(\theta_{s^\star}\mid D^H_{s^\star})
\propto
p_0(\theta_{s^\star})
\prod_{i,j}
p_{\mathrm{ord}}
\left(
y^H_{s^\star ij}
\mid
\theta_{s^\star}-\widehat{\beta}^H_i-\widehat{\rho}^H_j,
\widehat{\mathbf c}^H
\right).
\]
Fold-specific rulers are linked to the full-data human ruler with a robust
affine map
\[
\theta_{\mathrm{anchor}} = a + b\,\theta_{\mathrm{fold}},
\]
estimated on the overlapping training systems using Huber regression. The
linked posteriors are then interpolated back onto the common anchor grid.

\paragraph{Pairwise metrics.}
Out-of-fold human-reference and judge-based system posteriors are used to
compute posterior predictive pairwise probabilities
\[
g_{ab}
=
\mathbb E_{\pi_a,\pi_b}
\left[
\sigma(\theta_a-\theta_b)
\right].
\]
The implementation evaluates these probabilities exactly on the shared grid by
forming the kernel
\[
K_{uv}=\sigma(\theta_u-\theta_v)
\]
and computing \(p_a^\top K p_b\) for each system pair. nSMF is then computed
from signed margins \(\delta_{ab}=2g_{ab}-1\):
\[
\mathrm{nSMF}
=
1-
\frac{
\sum_{a<b}(\delta^m_{ab}-\delta^H_{ab})^2
}{
\sum_{a<b}(\delta^H_{ab})^2
}.
\]
The decomposition reports normalized magnitude and directional losses,
\(L_{\mathrm{mag}}\) and \(L_{\mathrm{dir}}\), so that
\[
\mathrm{nSMF}=1-L_{\mathrm{mag}}-L_{\mathrm{dir}}.
\]

Support-aware diagnostics use posterior dominance probabilities rather than
predictive probabilities. The false separation rate uses
\[
\tau_H=\tau_L=0.8
\]
unless otherwise stated. A false separation occurs when the human ruler does
not support a pair,
\[
|2p^H_{ab}-1|<\tau_H,
\]
but the judge asserts a high-confidence separation,
\[
|2p^m_{ab}-1|\ge\tau_L.
\]
The illustrative risk-sensitive decision tables additionally impose an FSR
tolerance of \(0.30\); this is a downstream decision tolerance, not a fitted
model parameter.

\paragraph{Transfer intervals.}
For each held-out system and judge, we compute the absolute residual
\[
r^m_s
=
|\hat\theta^H_s-\hat\theta^m_s|
\]
between the human-reference posterior mean and the judge-based posterior mean.
We also compute a normalized residual
\[
r^m_{s,\mathrm{norm}}
=
\frac{
|\hat\theta^H_s-\hat\theta^m_s|
}{
\hat\sigma^m_s+10^{-6}
}.
\]
For each judge and dimension, the transfer interval half-width is the
empirical order-statistic quantile with \(\alpha=0.05\):
\[
q_{1-\alpha}
=
\mathrm{Quantile}_{1-\alpha}\{r^m_s\}.
\]
The implementation uses the split-conformal order statistic
\[
k=\left\lceil (n+1)(1-\alpha)\right\rceil,
\]
clipped to the number of available held-out systems. Because LOOCV folds are
dependent and \(S\) is small, these intervals are reported as empirical
transfer diagnostics rather than exact conformal guarantees.

\paragraph{Distributional fidelity.}
For each held-out system--item pair, the judge-based posterior is mapped back
through the human response model to obtain a predicted human score
distribution. The prediction marginalizes over the judge-based system
posterior and over the empirical distribution of human rater severities:
\[
p(y=k\mid D^m_s,i)
=
\int
p(\theta_s\mid D^m_s)
\left[
\frac{1}{J}
\sum_{j=1}^{J}
p_{\mathrm{ord}}
\left(
k\mid
\theta_s-\widehat\beta_i^H-\widehat\rho_j^H,
\widehat{\mathbf c}^H
\right)
\right]
d\theta_s.
\]
We compare this predicted distribution against the empirical human histogram
for the same held-out system--item pair. The raw-score baseline is the raw
judge score distribution for that item; in the deterministic setting this is a
one-hot distribution.

Distributional fidelity is measured using ordinal Earth Mover's Distance
(EMD). The ground cost is derived from the fold-specific human cutpoints. We
map cutpoints to category locations using interior midpoints and endpoint
extrapolation, then use adjacent category distances as the transport costs. The
reported EMD values use the raw cutpoint-derived distances in latent units.

\section{Additional Methodological Details}
\label{app:additional-methodological-details}

\subsection{Diagnostic assumptions and operational thresholds.}
Table~\ref{tab:app-diagnostic-assumptions} summarizes the assumptions behind
the main diagnostics and how we interpret violations. The thresholds used in the
paper are operational decision rules rather than universal validity constants.
In particular, the MNSQ interval $[0.5,1.5]$, the supported-resolution threshold
$\tau_H=0.8$, the judge support threshold $\tau_L=0.8$, the illustrative
risk-sensitive FSR tolerance $0.30$, and the
$\Delta^{95}/\mathrm{Spread}_{80}$ bands are used to make the decision protocol
auditable and reproducible. They should be adjusted when the downstream use case
requires a different tolerance for noise, unsupported separation, or measurement
coarseness.

The diagnostics are therefore not intended to produce an absolute validity
certificate. They serve as claim-calibration devices: they indicate whether a
benchmark dimension supports fine-grained selection, only coarse or warned use,
or refusal; and whether a judge should be treated as a coherent instrument,
a flagged instrument, or an inadmissible one under the declared decision target.

\begin{table}[ht]
\centering
\small
\caption{
Assumptions and interpretation of the main diagnostics. Thresholds are
operational decision rules used for reproducible claim calibration, not
universal validity constants.
}
\label{tab:app-diagnostic-assumptions}
\begin{tabular}{L{1.9cm}L{3.0cm}L{3.4cm}L{3.1cm}}
\toprule
\textbf{Diagnostic}
& \textbf{Assumption}
& \textbf{What violation means}
& \textbf{How we mitigate} \\
\midrule
MFRM ruler
& Each rubric dimension is approximately unidimensional; item and rater effects are additive.
& The fitted ruler may collapse multiple constructs or hide judge/item interactions.
& Analyze dimensions separately; report fit diagnostics; refuse or warn on weak rulers. \\
MNSQ fit
& Residuals should behave like model-implied noise under the ordered response model.
& High values indicate unpredictability/noise; low values indicate rigidity or over-determinism.
& Use as operational diagnostic, not absolute validity proof; report sensitivity. \\
CSEM / $\Delta^{95}$
& Local Fisher information approximates measurement precision on the latent ruler.
& Large values imply the benchmark cannot support fine-grained separation.
& Compare to occupied system spread; pair with supported resolution. \\
Supported resolution
& Posterior dominance probabilities reflect finite-sample support for pairwise distinctions.
& Low SR means the benchmark cannot justify many pairwise claims.
& Report alongside precision to characterize supported comparisons. \\
nSMF
& Posterior predictive pairwise margins are the target for risk-sensitive comparison geometry.
& Good nSMF does not imply item-level coherence or distributional substitution.
& Decompose into $L_{\mathrm{mag}}$ and $L_{\mathrm{dir}}$; combine with Stage~2 and EMD. \\
FSR
& Human-unsupported pairs should not be confidently separated by the judge.
& High FSR indicates overconfident unsupported comparisons.
& Use as guardrail with declared tolerance; sensitivity in appendix. \\
EMD
& Human score histograms are the observable target for distributional substitution.
& Low EMD does not imply good system ranking; high EMD may reflect poor distributional calibration.
& Treat as separate downstream target, not universal metric. \\
Transfer intervals
& Cross-fitted residuals approximate future system transfer error.
& Coverage may fail under distribution shift or unstable folds.
& Report empirical coverage; do not claim exact conformal validity. \\
\bottomrule
\end{tabular}
\end{table}

In the main experiments we keep these thresholds fixed across datasets and
dimensions to avoid post hoc tuning. Sensitivity analyses can be used to replace
the illustrative tolerances with stricter or looser operating points for a
specific deployment setting.

\subsection{Operational decision protocol}
\label{app:operational-flowchart}

\begin{figure}[htbp]
  \centering
  \includegraphics[width=0.7\linewidth]{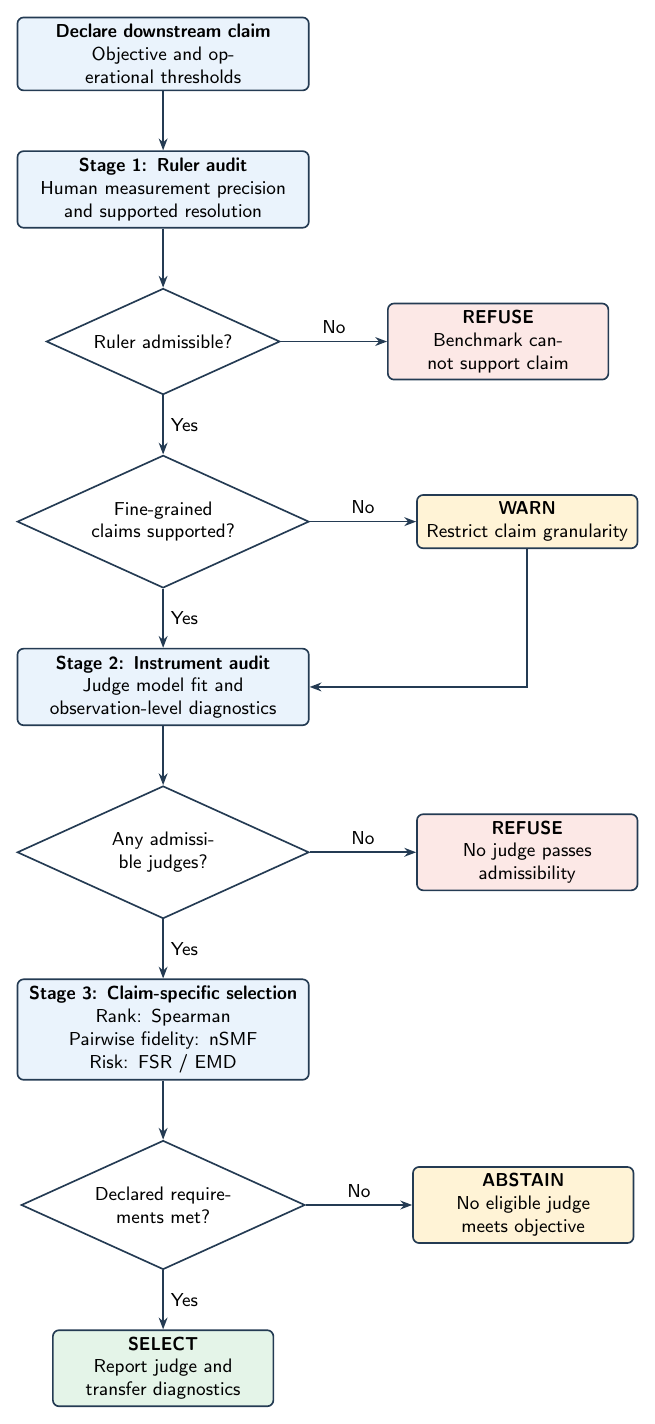}
\caption{
Operational decision protocol. Stage~1 determines ruler
admissibility and supported claim granularity; Stage~2 filters
judges by model fit; Stage~3 applies the declared objective
among admissible judges. \textsc{Warn} restricts interpretation,
\textsc{Refuse} indicates failed admissibility, and
\textsc{Abstain} indicates that no admissible judge meets the
Stage~3 requirement. Transfer intervals are diagnostic and
do not determine selection.
}
\label{fig:operational-decision-flowchart}
\end{figure}

The practitioner first declares the downstream claim and its
operational thresholds. The protocol then checks ruler
admissibility, filters the judge pool, and applies the
claim-specific objective. The flowchart in Figure \ref{fig:operational-decision-flowchart} summarizes these
decisions and distinguishes a failed admissibility gate
(\textsc{Refuse}) from an unmet Stage~3 requirement after
admissibility (\textsc{Abstain}). A \textsc{Warn} qualification
limits the claims supported by a blunt ruler.

\subsection{Krippendorff-derived cutpoint initialization}
\label{app:krippendorff-cutpoints}

The ordered-logistic models require \(K-1\) cutpoints, but these cutpoints are
not directly observed from the raw Likert labels. We therefore initialize the
human cutpoints from an empirical ordinal geometry derived from Krippendorff's
alpha framework, following the distance-aware treatment of ordinal disagreement
used by \citet{benito-santos_beyond_2025}. The resulting geometry supplies starting values and centers
for the weak cutpoint priors; the cutpoints are still estimated in Stage~1.

For each dataset dimension, we first restrict the initialization step to human
ratings. The ratings are reshaped into item-level score lists by pivoting over
\[
(\texttt{item\_id},\texttt{system\_id},\texttt{dimension})
\]
and collecting the available human rater scores. In the reported experiments,
only complete three-rater item triples are passed to the reliability routine.
Scores are kept on the original \(1,\ldots,K\) ordinal scale, with \(K=5\).

The implementation then calls the ordinal Krippendorff routine
\[
\texttt{alpha\_per\_item}
\left(
  \texttt{level\_of\_measurement=``ordinal''},
  \texttt{value\_domain}=\{1,\ldots,K\}
\right),
\]
and extracts the associated Krippendorff-derived ordinal distance matrix. This
matrix encodes the empirical distances between ordinal labels induced by the
human marginal label frequencies: adjacent categories are treated as more
similar than distant categories, but the distances are not assumed to be
uniformly spaced. In this sense, the initialization inherits the same
distance-aware ordinal geometry used in Krippendorff-style disagreement
measurement.

Let \(n_k\) denote the marginal frequency of category \(k\) in the human
ratings for the dimension. The Krippendorff ordinal distance between labels
\(i\) and \(j\), with \(i\le j\), is computed from the cumulative frequency of
the intervening categories:
\[
d_{ij}
=
\left(
\sum_{k=i}^{j} n_k
-
\frac{n_i+n_j}{2}
\right)^2 .
\]
Collecting these pairwise distances gives a symmetric ordinal distance matrix
\(D\in\mathbb R^{K\times K}\). This matrix is an empirical description of
human scale geometry; it is not a fitted measurement model by itself.

We convert this Krippendorff-derived distance geometry into \(K-1\) ordered
initial cutpoint locations using the implementation routine
\[
\mathbf c^{\mathrm{init}}
=
\texttt{prepare\_cem\_cutpoints}
\left(
  D,
  \texttt{target\_logit\_range}=6.0
\right).
\]
The function name is historical; substantively, the input is the
Krippendorff-derived ordinal distance geometry. The target logit range fixes the
scale of the initialization, while preserving the relative spacing implied by
the human ordinal distances. Thus, the initial thresholds are not equally spaced
by assumption. They reflect empirical human category use and the
Krippendorff-derived distances between labels.

The resulting cutpoints are used as weak centers for the Stage~1 human ruler:
\[
\mathbf c^H
\sim
\mathcal N
\left(
\mathbf c^{\mathrm{init}}, 3^2 I
\right),
\qquad
c^H_1 < \cdots < c^H_{K-1}.
\]
The ordered transform enforces monotonicity, while the relatively wide prior
standard deviation allows the fitted model to move the thresholds away from the
initialization when the many-facet likelihood supports doing so. Consequently,
the Krippendorff-derived geometry is best understood as an empirical
ordinal-scale initialization, not as a fixed scoring rule.

When some ordinal categories are absent in a dimension, the
Krippendorff-derived geometry may not yield all \(K-1\) identifiable adjacent
thresholds. In that case, we complete the initialization with a smoothed
frequency-based surrogate. We add \(\alpha=0.5\) smoothing, compute cumulative
category probabilities,
\[
\widehat F_j
=
\frac{\sum_{k\le j}(n_k+\alpha)}
{\sum_{k=1}^{K}(n_k+\alpha)},
\qquad j=1,\ldots,K-1,
\]
and map them to logit-space thresholds,
\[
b_j
=
\log
\frac{\widehat F_j}{1-\widehat F_j}.
\]
If the observed Krippendorff-derived thresholds can be aligned to identifiable
adjacent category boundaries, we fit an affine map from the smoothed logit
thresholds to the observed thresholds and preserve the observed thresholds
exactly where available. If this alignment is not reliable, we fall back to the
centered and rescaled smoothed-frequency thresholds over the same target logit
range. This fallback is used only to produce a complete ordered initialization
for sparse dimensions; it is not treated as substantive evidence about the
construct.

The same human cutpoint scale is later used to anchor judge calibration. In
Stage~2, each judge receives judge-specific ordered cutpoints
\(\mathbf c^L_m\), initialized and weakly centered on the posterior mean human
cutpoints:
\[
\mathbf c^L_m
\sim
\mathcal N
\left(
\widehat{\mathbf c}^H, 2^2 I
\right),
\qquad
c^L_{m1}<\cdots<c^L_{m,K-1}.
\]
This lets each judge express its own category compression, expansion, or
threshold shifts while keeping the judge instrument linked to the human ruler.

\subsection{HiTZ-BASSE System Definition Details}
\label{app:hitz-basse-system-definition}

HiTZ-BASSE requires one additional preprocessing convention because its
evaluated outputs are not naturally interpreted as a set of base models only.
Several entries correspond to distinct generation configurations: different
source conditions, prompting strategies, or system variants that may share a
model family but produce different summaries. We therefore define a
\emph{system} as an evaluated generation configuration rather than as a unique
base model.

Concretely, the \texttt{system\_id} used in the pipeline is the identifier of the
configuration whose outputs would occupy a separate entry in a leaderboard. We
do not collapse configurations that share an underlying model, nor do we average
over prompt/source variants before fitting the measurement model. Each
configuration receives its own latent location \(\theta_s\), and the many-facet
model treats it as the entity whose quality is being measured:
\[
\eta^H_{sij}
=
\theta^H_s-\beta^H_i-\rho^H_j .
\]
Here, \(s\) indexes the HiTZ-BASSE generation configuration, \(i\) indexes the
shared input item, and \(j\) indexes the human rater. This choice aligns the
statistical unit with the downstream decision problem: if two configurations
produce different summaries and would be compared as separate leaderboard
entries, then the framework evaluates them as separate systems.

This convention also determines the cross-validation unit. In Stage~3,
leave-one-system-out cross-validation removes all ratings associated with one
HiTZ-BASSE \texttt{system\_id}: all items, all human raters, and all LLM-judge
ratings for that generation configuration are held out together. Stages~1 and~2
are then refit on the remaining configurations, and the held-out configuration is
measured from either its human ratings or its judge ratings. This prevents the
held-out system location from leaking into the human ruler or judge calibration.

The implication is that HiTZ-BASSE results should be interpreted as
configuration-level validation, not as claims about model families in isolation.
For example, if two outputs come from the same underlying model but use
different prompts or source conditions, the framework estimates two distinct
\(\theta_s\) values. Conversely, any statement about a judge's performance on
HiTZ-BASSE concerns its ability to recover the human-linked ordering and
pairwise geometry of these evaluated configurations.

The main HiTZ-BASSE experiments use the default dataset loader and the same
five-category ordinal preprocessing as SummEval. Scores are checked to lie in
\(\{1,\ldots,5\}\), converted internally to zero-based labels, and factorized into
item, system, rater, and dimension indices. LLM judge outputs are aligned to the
same \((\texttt{system\_id},\texttt{item\_id},\texttt{dimension})\) structure as
the human ratings. When judge files contain repeated sampled scores in
\texttt{score\_list}, the deterministic main experiments use the modal score as
the hard ordinal judgment; repeated-score soft-label support remains available in
the implementation but is not used for the reported HiTZ-BASSE tables.

This convention is deliberately conservative. It avoids claiming that the method
has validated a base model globally when the evidence concerns a particular
generation setup. It also makes the refusal and warning cases in HiTZ-BASSE more
interpretable: when the framework refuses fluency because of ruler resolution or coherence because no judge passes Stage~2, the
claim is that the benchmark--judge pair cannot support reliable
configuration-level comparison under the observed annotation design.

\subsection{LLM judge models}
\label{app:judge-models}

We evaluate nine LLM judge configurations. The judge pool was chosen to cover
different model families and capacity regimes while keeping the evaluation
reproducible with open-weight or open-access models. Each judge is treated as a
fixed measurement instrument: we do not fine-tune, ensemble, or adapt the judge
during calibration. The only learned judge-specific quantities in our framework
are the ordinal response thresholds estimated in Stage~2.

\begin{table}[ht]
\centering
\small
\caption{
LLM judge configurations used in the experiments. Names are reported as they
appear in the result files, with normalized display names used in the paper.
All judges are evaluated independently on every dataset dimension.
}
\label{tab:app-judge-models}
\begin{tabular}{lll}
\toprule
\textbf{Display name} & \textbf{Model identifier} & \textbf{Family} \\
\midrule
GPT-OSS-120B       &  \texttt{openai/gpt-oss-120b} & GPT-OSS \\
GPT-OSS-20B        & \texttt{openai/gpt-oss-20b}   & GPT-OSS \\
DeepSeek-v3.2      & \texttt{deepseek/deepseek-v3.2}                                & DeepSeek \\
Qwen3-Next-80B     & \texttt{Qwen3-Next-80B-A3B} / \texttt{qwen/qwen3-next-80b-a3b} & Qwen \\
Qwen3-14B          & \texttt{qwen/qwen3-14b}                               & Qwen \\
Llama-3.3-70B      & \texttt{meta-llama/llama-3.3-70b-instruct}                                & Llama \\
Llama-3.2-3B       & \texttt{meta-llama/llama-3.2-3b-instruct}        & Llama \\
Gemma-3-27B        & \texttt{google/gemma-3-27b-it}                                  & Gemma \\
Gemma-3-4B         & \texttt{google/gemma-3-4b-it}                                   & Gemma \\
\bottomrule
\end{tabular}
\end{table}
\paragraph{Judge inference settings.}
All LLM judge scores were generated through OpenRouter using the fixed prompt
templates reported below. We used deterministic decoding with temperature set to
\(0\) for all judge configurations. No sampling-based ensembling, self-consistency,
or repeated prompting is used in the main experiments. Thus, each
\((\texttt{system\_id},\texttt{item\_id},\texttt{dimension},\texttt{judge})\)
cell contributes a single ordinal score to the reported hard-label pipeline.

For SummEval, judges were instructed to return a JSON object containing the
field \texttt{score}; the numerical value was parsed from that field. For
HiTZ-BASSE, judges were instructed to produce feedback followed by
\texttt{[RESULT]} and an integer score between 1 and 5; the score was extracted
from the integer following \texttt{[RESULT]}. Invalid or unparsable generations
were excluded before fitting the measurement models.

All judges produce ordinal scores on the same five-category scale as the human
annotations. The raw LLM output files are stored as parquet files and loaded from
the benchmark-specific judge folder. In the main experiments, each judge output
is represented as a deterministic hard score. If the file contains
\texttt{generated\_score}, the column is renamed to \texttt{score}. If the file
contains \texttt{score\_list}, the deterministic main experiments use the modal
score as the hard judgment. The same implementation can also convert
\texttt{score\_list} into empirical soft labels, but the reported main tables use
deterministic ordinal scores.

Each judge row is aligned to the same
\[
(\texttt{system\_id}, \texttt{item\_id}, \texttt{dimension})
\]
structure as the human ratings. The judge identity is stored in
\(\texttt{rater\_id}\) and later factorized as the Stage~2 rater facet. Thus,
within the many-facet notation, an LLM judge is treated analogously to a rater
only at the calibration stage: it has repeated ordinal observations over the same
system--item design, but it receives judge-specific response thresholds rather
than a human-rater severity parameter.

The judge models are not compared as generation systems in this paper. They are
used only as evaluators of outputs already present in the three benchmarks.
Accordingly, a high or low score for a judge does not imply that the underlying
model family is generally better or worse as a generation model. It only
describes how well that judge configuration, under the fixed scoring prompt and
decoding setup used to generate the result files, behaves as a measurement
instrument for the benchmark dimension being audited.

For every judge \(m\), Stage~2 estimates a separate ordered threshold vector
\[
\mathbf c^L_m = (c^L_{m,1},\ldots,c^L_{m,K-1}),
\qquad K=5,
\]
centered on the human cutpoints. This design allows judges to differ in
harshness, leniency, category compression, or category expansion without treating
such global scale-use differences as prediction errors. Observation-level
incoherence is instead assessed through Stage~2 infit/outfit diagnostics.

All reported Stage~3 metrics are computed separately for each judge, dataset,
and dimension. No judge outputs are pooled across model families. When the
decision protocol reports a selected judge, the selection is therefore
benchmark-conditional and dimension-conditional: it identifies the judge whose
outputs best support the declared downstream use case under the audited human
ruler, not a globally valid evaluator.

\vspace{1cm}

\begin{promptbox}{SummEval Template Prompt}

\noindent \textbf{Task:} Evaluate the quality of summaries written for a news article.

\medskip

\noindent \textbf{Instructions (steps):}
\begin{enumerate}
    \item Carefully read the news article; be aware of the information it contains.
    \item Read the proposed summary.
    \item Rate the summary on a scale from 1 (worst) to 5 (best) for ``\{dimension\}'' according to its definition.
\end{enumerate}

\noindent \textbf{Definition of ``\{dimension\}'':}\\
\{dimension\_defs\}

\medskip

\noindent \textbf{Scale:}
\begin{itemize}
    \item 1 = worst, 5 = best (no additional textual anchors for intermediate scores are provided).
\end{itemize}

\noindent Return the numerical score in a json object with the following format AFTER your reasoning:
\texttt{\{"score": <score>\}}

\medskip

\noindent \textbf{Article:}\\
\{article\}

\medskip

\noindent \textbf{Summary:}\\
\{summary\}

\end{promptbox}

\vspace{1cm}
\hrule
\vspace{1cm}

\begin{promptbox}{HiTZ-BASSE Template Prompt}

\noindent \textbf{\#\#\# Task Description:}\\
An instruction, a response to evaluate, and a score rubric representing an evaluation criterion are given.

\begin{enumerate}
    \item Write detailed feedback that assesses the quality of the response strictly based on the given score rubric, not evaluating in general.
    \item After writing feedback, write a score that is an integer between 1 and 5. You should refer to the score rubric.
    \item The output format should look as follows: ``(write a feedback for criteria) [RESULT] (an integer number between 1 and 5)''
    \item Please do not generate any other opening, closing, or explanations.
\end{enumerate}

\noindent \textbf{\#\#\# The instruction to evaluate:}\\
\{instruction\}

\medskip

\noindent \textbf{\#\#\# Response to evaluate:}\\
\{response\}

\medskip

\noindent \textbf{\#\#\# Score Rubrics:}\\
\{rubric\}

\medskip

\noindent \textbf{\#\#\# Feedback:}

\end{promptbox}

\vspace{1cm}
\hrule
\vspace{1cm}

\begin{promptbox}{HANNA Template Prompt}

\noindent \textbf{Prompt:}\\
\{prompt\}

\medskip

\noindent \textbf{Target Story:}\\
\{story\}

\medskip

\noindent \textbf{Guidelines:}\\
\{dimension\_defs\}

\medskip

\noindent Rate the story on a scale from 1 to 5 on \{dimension\}
and explain your answer. Use the provided guidelines. \textbf{Rating:}

\end{promptbox}

\section{Sensitivity analyses}
\label{app:sensitivity}

We examine how operational thresholds affect judge selection across 15 dataset--dimension settings:
four in SummEval, five in HiTZ-BASSE, and six in HANNA.
All analyses reuse the fitted models, held-out posteriors, and fit
diagnostics; no models are refitted. Unless otherwise stated, the
baseline uses $\tau_H=\tau_L=0.80$, an FSR tolerance of $\gamma=0.30$,
and an admissible interval of $[0.5,1.5]$ for both infit and outfit
MNSQ. The reported baseline uses mid-dominance.

\subsection{Operational decision thresholds}
\label{app:threshold-sensitivity}

We vary the Stage~3 human-support threshold $\tau_H$, judge-support
threshold $\tau_L$, FSR tolerance $\gamma$, and Stage~2 MNSQ interval.
The Stage~1 assessments remain fixed. The full factorial grid contains
$5\times5\times5\times3=375$ policies, giving 5,625
dataset--dimension--policy comparisons for each selection objective.
We also vary each parameter separately while holding the others at
baseline.

For Rank, nSMF, and Risk, agreement means retaining the same selected
judge, or selecting no judge under both policies.
Outcome agreement instead compares the operational decision state,
independently of judge identity. Thus, a transition from refusal to
abstention can preserve non-selection while changing the operational
outcome. Grid frequencies describe the tested policies; they are not
posterior probabilities or estimates of selection accuracy.

\begin{table}[htbp]
\centering
\small
\setlength{\tabcolsep}{3.5pt}
\caption{
Operational sensitivity across 15 dataset--dimension settings.
The factorial row reports selection agreement with baseline.
Other rows count settings with changed selections, in the order
of the tested values, with other parameters fixed.
Matching non-selections count as agreement.
}
\label{tab:rebuttal-sensitivity-summary}
\resizebox{\linewidth}{!}{%
\begin{tabular}{llccc}
\toprule
Analysis & Tested values & Rank & nSMF & Risk \\
\midrule
Full factorial grid
& 375 policies
& 88.9\% & 88.9\% & 68.2\% \\

Human support $\tau_H$
& .70 / .75 / .80 / .85 / .90
& 0 / 0 / 0 / 0 / 0
& 0 / 0 / 0 / 0 / 0
& 5 / 4 / 0 / 3 / 5 \\

Judge support $\tau_L$
& .70 / .75 / .80 / .85 / .90
& 0 / 0 / 0 / 0 / 0
& 0 / 0 / 0 / 0 / 0
& 3 / 2 / 0 / 1 / 4 \\

FSR tolerance $\gamma$
& .20 / .25 / .30 / .35 / .40
& 0 / 0 / 0 / 0 / 0
& 0 / 0 / 0 / 0 / 0
& 6 / 4 / 0 / 2 / 2 \\

MNSQ interval
& [.5,1.3] / [.5,1.5] / [.5,2.0]
& 1 / 0 / 4
& 1 / 0 / 4
& 2 / 0 / 0 \\
\bottomrule
\end{tabular}%
}
\end{table}

Across the joint grid, rank and unconstrained nSMF selections retain
their baseline choices in 88.9\% of comparisons, and risk-sensitive
selections in 68.2\%
(Table~\ref{tab:rebuttal-sensitivity-summary}).
Rank and unconstrained nSMF do not depend on the support thresholds
or FSR tolerance by construction; their changes arise from the
MNSQ admissibility gate.
Risk-sensitive selection responds to both admissibility and the
declared separation requirements. For example, tightening
$\gamma$ from 0.30 to 0.20 increases risk abstentions from
2 to 7 of the 15 settings.

Sensitivity differs substantially across dimensions
(Table~\ref{tab:rebuttal-sensitivity-dimensions}).
Risk-selection agreement is 96.8\% for SummEval coherence, but
1.6\% for SummEval consistency and 19.7\% for HiTZ-BASSE 5W1H.
Consequently, the aggregate agreement does not establish a
policy-independent risk winner: the support thresholds and
acceptable FSR must accompany the reported selection.

\begin{table}[htbp]
\centering
\small
\setlength{\tabcolsep}{3.5pt}
\caption{
Per-dimension agreement across the 375-policy grid.
Rank, nSMF, and Risk report percentages retaining the baseline
selected judge, counting matching non-selections as agreement.
Outcome reports agreement in operational decision state,
irrespective of judge identity.
}
\label{tab:rebuttal-sensitivity-dimensions}
\begin{tabular}{llrrrr}
\toprule
Dataset & Dimension & Rank & nSMF & Risk & Outcome \\
\midrule
SummEval & coherence
& 100.0\% & 100.0\% & 96.8\% & 96.8\% \\
SummEval & consistency
& 66.7\% & 66.7\% & 1.6\% & 64.0\% \\
SummEval & fluency
& 100.0\% & 100.0\% & 96.0\% & 96.0\% \\
SummEval & relevance
& 100.0\% & 100.0\% & 48.8\% & 48.8\% \\
\midrule
HiTZ-BASSE & 5W1H
& 66.7\% & 66.7\% & 19.7\% & 27.2\% \\
HiTZ-BASSE & coherence
& 66.7\% & 66.7\% & 94.1\% & 66.7\% \\
HiTZ-BASSE & consistency
& 66.7\% & 66.7\% & 100.0\% & 66.7\% \\
HiTZ-BASSE & fluency
& 100.0\% & 100.0\% & 100.0\% & 100.0\% \\
HiTZ-BASSE & relevance
& 66.7\% & 66.7\% & 97.1\% & 66.7\% \\
\midrule
HANNA & coherence
& 100.0\% & 100.0\% & 61.6\% & 89.6\% \\
HANNA & complexity
& 100.0\% & 100.0\% & 19.2\% & 64.0\% \\
HANNA & empathy
& 100.0\% & 100.0\% & 56.0\% & 100.0\% \\
HANNA & engagement
& 100.0\% & 100.0\% & 56.8\% & 60.0\% \\
HANNA & relevance
& 100.0\% & 100.0\% & 80.0\% & 82.4\% \\
HANNA & surprise
& 100.0\% & 100.0\% & 95.2\% & 95.2\% \\
\bottomrule
\end{tabular}
\end{table}

\subsection{Instrument admissibility}
\label{app:mnsq-sensitivity}

Table~\ref{tab:rebuttal-sensitivity-mnsq} isolates the effect of the
Stage~2 admissibility interval. Both infit and outfit must lie within
the stated interval. Changing this interval changes eligibility,
without changing the fitted judges or their measured fit statistics.

The consequences depend on the benchmark. For HiTZ-BASSE 5W1H,
tightening the interval from $[0.5,1.5]$ to $[0.5,1.3]$ reduces
the number of admissible judges from seven to two.
HiTZ-BASSE coherence, consistency, and relevance have no admissible
judge at baseline, but each admits at least one under $[0.5,2.0]$.
These Stage~2 counts do not override Stage~1 requirements.

Across all 15 settings, widening the interval to $[0.5,2.0]$
reduces framework refusals from four to one, while increasing
risk abstentions from two to five. Admitting a judge therefore
does not necessarily produce a risk-sensitive selection:
the admitted judges must also satisfy the FSR bound.

\begin{table}[htbp]
\centering
\small
\setlength{\tabcolsep}{3.5pt}
\caption{
Stage~2 sensitivity to the admissible MNSQ interval.
Entries count passing judges over judges evaluated.
Both infit and outfit must lie in the stated closed interval;
Stage~1 admissibility is assessed separately.
}
\label{tab:rebuttal-sensitivity-mnsq}
\begin{tabular}{llccc}
\toprule
Dataset & Dimension
& $[0.5,1.3]$ & $[0.5,1.5]$ & $[0.5,2.0]$ \\
\midrule
SummEval & coherence   & 9/9 & 9/9 & 9/9 \\
SummEval & consistency & 5/9 & 7/9 & 9/9 \\
SummEval & fluency     & 4/9 & 5/9 & 8/9 \\
SummEval & relevance   & 9/9 & 9/9 & 9/9 \\
\midrule
HiTZ-BASSE & 5W1H        & 2/9 & 7/9 & 7/9 \\
HiTZ-BASSE & coherence   & 0/9 & 0/9 & 1/9 \\
HiTZ-BASSE & consistency & 0/9 & 0/9 & 1/9 \\
HiTZ-BASSE & fluency     & 1/9 & 3/9 & 6/9 \\
HiTZ-BASSE & relevance   & 0/9 & 0/9 & 6/9 \\
\midrule
HANNA & coherence  & 8/9 & 9/9 & 9/9 \\
HANNA & complexity & 8/9 & 9/9 & 9/9 \\
HANNA & empathy    & 9/9 & 9/9 & 9/9 \\
HANNA & engagement & 8/9 & 9/9 & 9/9 \\
HANNA & relevance  & 9/9 & 9/9 & 9/9 \\
HANNA & surprise   & 9/9 & 9/9 & 9/9 \\
\bottomrule
\end{tabular}
\end{table}

\section{Effect on operational judge selection}
\label{app:decision-impact}

We compare baseline framework decisions with selection by
raw-score Spearman correlation
(Table~\ref{tab:operational-decision-impact}).
Before applying admissibility gates, calibration changes the
Spearman winner in 6 of 15 settings.
The operational rank outcome differs from the raw-score winner
in 9 settings.

Risk-sensitive evaluation selects a judge in nine settings;
in each, the selected judge differs from the raw-score Spearman
winner. The remaining settings comprise four refusals and two
abstentions. Thus, the 15 differences in risk outcomes include
both changes of judge and decisions not to select one.
These comparisons describe the practical effects of calibration,
admissibility, and the declared objective.

\begin{table}[htbp]
\centering
\small
\setlength{\tabcolsep}{3.5pt}
\caption{
Baseline differences between correlation-based selection and
framework decisions across 15 settings.
Ungated comparisons consider all judges.
Operational comparisons count selection versus non-selection
as a difference.
The selected-only comparison uses the nine settings with a
risk-sensitive selection.
The final two rows report outcome totals, rather than changes.
}
\label{tab:operational-decision-impact}
\begin{tabular}{p{0.70\linewidth}rr}
\toprule
Comparison or operational outcome & Count & \% \\
\midrule
Raw-score versus latent Spearman winner, before gates
& 6/15 & 40.0 \\

Latent Spearman winner versus operational rank outcome
& 5/15 & 33.3 \\

Raw-score Spearman winner versus operational rank outcome
& 9/15 & 60.0 \\

Raw-score Spearman winner versus operational nSMF outcome
& 10/15 & 66.7 \\

Raw-score Spearman winner versus operational risk outcome
& 15/15 & 100.0 \\

Raw-score Spearman winner versus risk-selected judge,
conditional on selection
& 9/9 & 100.0 \\
\midrule
Framework refusals
& 4/15 & 26.7 \\

Risk abstentions after Stage~1/2 admissibility
& 2/15 & 13.3 \\
\bottomrule
\end{tabular}
\end{table}

\section{Synthetic perturbation definitions}
\label{app:synthetic}

We use a small synthetic judge suite as a diagnostic stress test for the proposed validation framework. Each synthetic judge outputs ordinary ordinal scores in $\{1,\ldots,5\}$ for every system--item pair, so the outputs can be evaluated by the same raw-score baselines used for real LLM judges, including system-level Spearman correlation with human averages. The perturbations are not intended to model all possible LLM-judge failures. They isolate the failure modes needed for the paper's main claim: rank agreement alone does not determine whether a judge preserves human-supported pairwise decisions, margins, or uncertainty. 
\paragraph{Default parameters.}
Unless otherwise stated, the synthetic suite uses rounded human means as the aggregate identity, with random seed $42$. The fixed perturbations use the following default parameters: compression uses $\lambda=0.5$; over-separation uses $\alpha=2.0$; false confidence on close systems uses adjacent-gap threshold $0.25$ and target gap $0.45$; missed separation uses gap threshold $0.12$ and target gap $0.03$; the local direction flip uses the middle-adjacent pair with the largest locally weighted gap; and the random-noise control uses $\sigma=0.8$ with seed $321$. For matched raw-Spearman controls, the default tolerance is $\epsilon=0.03$. When needed, the equalizer-noise layer searches $\sigma\in[0,1.5]$ over $16$ grid points and seeds $\{1001,1002,1003\}$. The matched perturbation grids are $\lambda\in[0.05,1.0]$ for compression, $\alpha\in[1.0,5.0]$ for over-separation, target gap $\in[0.20,1.80]$ for false confidence, and target gap $\in[0.00,0.12]$ for missed separation.

\paragraph{Empirical aggregate identity.}
All perturbations start from an empirical aggregate identity judge. For each system--item pair $(s,i)$, let
\[
\bar y^H_{si}
=
\frac{1}{J}\sum_j y^H_{sij}
\]
be the mean human rating across raters. The identity synthetic judge is
\[
z_{si}
=
\mathrm{clip}_{1,5}
\left(
\mathrm{round}(\bar y^H_{si})
\right).
\]
Using the aggregate rather than a single human rater avoids an artifact in which a perturbation of one noisy rater can appear closer to the human aggregate than the rater itself.

\paragraph{Scale-use and item-assignment controls.}
The lenient-shift control adds one category to each identity
score, capped at five. The three-level collapse maps
$\{1,2\}\mapsto2$, $3\mapsto3$, and $\{4,5\}\mapsto4$.
The within-system permutation randomly reassigns each system's
scores across items, preserving its score multiset and mean
exactly while disrupting item-level alignment.

\paragraph{Rank-preserving compression.}
The compression judge preserves the ordering of systems but shrinks between-system differences. Let
\[
\mu_s=\frac{1}{I}\sum_i z_{si},
\qquad
\bar\mu=\frac{1}{S}\sum_s \mu_s
\]
be the identity judge's system mean and grand mean. Compression defines
\[
\mu'_s
=
\bar\mu+\lambda(\mu_s-\bar\mu),
\qquad 0<\lambda<1.
\]
The transformed system means are mapped back to item-level ordinal scores by shifting each system's original residual pattern and clipping/rounding to $\{1,\ldots,5\}$. This perturbation should preserve raw rank agreement relatively well, while reducing human-supported margins. Its expected diagnostic channel is $L_{\mathrm{mag}}$, nSMF, and support recall.

\paragraph{Rank-preserving over-separation.}
The over-separation judge applies the complementary transformation
\[
\mu'_s
=
\bar\mu+\alpha(\mu_s-\bar\mu),
\qquad \alpha>1.
\]
This preserves the ordering of systems but exaggerates distances between them. It is designed to test whether a judge can obtain high raw rank agreement while confidently separating systems that humans do not distinguish. Its expected diagnostic channel is false separation rate (FSR), support precision, $L_{\mathrm{mag}}$, and nSMF.

\paragraph{False confidence on close systems.}
This perturbation targets adjacent systems that are close under the human aggregate. Systems are sorted by $\mu_s$, and adjacent gaps below a threshold are increased to a target gap. The transformed means are then converted back to ordinal item-level scores using the same residual-preserving mapping. The global rank order is preserved, but ambiguous or weakly separated pairs are made artificially distinct. This judge is intended to activate FSR and support-precision failures rather than direction loss.

\paragraph{Local direction flip.}
The direction-error judge swaps the item-aligned score patterns of one adjacent pair in the system ranking. The pair is chosen near the middle of the ranking, with preference for a relatively large local gap. 
Specifically, the priority is
\[
\frac{|\bar y^H_a-\bar y^H_b|}
{1+\left|(\bar y^H_a+\bar y^H_b)/2-\bar y^H\right|/(R_H/2)},
\]
where $R_H$ is the range of human system means. Seed $555$
controls tie-breaking. We swap the highest-priority pair's
item-aligned identity scores across all shared items.
This creates a localized pairwise direction error while avoiding a wholesale reversal of the leaderboard. Unlike the compression and support perturbations, this judge is expected to activate $L_{\mathrm{dir}}$.

\paragraph{Random-noise control.}
As a broad degradation control, we add independent Gaussian noise to each
identity score:
\[
z'_{si}
=
\mathrm{clip}_{1,5}
\left(
\mathrm{round}(z_{si}+\epsilon_{si})
\right),
\qquad
\epsilon_{si}\sim\mathcal N(0,\sigma^2).
\]
In the main synthetic table we use \(\sigma=0.8\). This perturbation is
substantial at the item level, changing nearly half of the scores, but much of
the noise averages out at the system level. It therefore illustrates a useful
failure mode of aggregate validation: raw system-level correlation and nSMF can
remain high even when item-level agreement degrades, while support-aware
diagnostics reveal increased unsupported separation.

\paragraph{Matched raw-Spearman controls.}
For the matched-correlation experiment, we tune selected perturbations to reach a target raw system-level Spearman $\rho^\star$ against human system means. For each pathology, a grid search varies its strength parameter, e.g. $\lambda$ for compression, $\alpha$ for over-separation, or the target adjacent gap for support perturbations. If a structured perturbation remains too rank-preserving to reach the target band, we add a small post-perturbation noise layer. We select candidates satisfying
\[
\left|
\rho_{\mathrm{raw}}(z',\bar y^H)-\rho^\star
\right|
\le \epsilon.
\]
Among candidates in the target band, we choose the one with the strongest raw-score pathology proxy, such as largest range expansion for over-separation or largest range contraction for compression.

The matching procedure uses only raw system-level Spearman and raw-score pathology summaries. It does not use Stage~2 fit, nSMF, FSR, EMD, or any other proposed diagnostic. Thus, the synthetic judges are not selected to favor the framework's metrics.

\paragraph{Reported summaries.}
For each synthetic judge, we report raw system-level Spearman against human system means, nSMF, its magnitude and direction components, and FSR. These diagnostics are chosen to show that different downstream validation questions are affected by different perturbations: compression primarily affects margin recovery, over-separation and false confidence affect unsupported separation, missed separation affects support recall, local flips affect direction loss, and random noise degrades all channels.

\section{Stage 1 benchmark cards}

\begin{table}[H]
\centering
\scriptsize
\caption{Full Stage~1 benchmark audit cards. SR is supported resolution at the declared human certainty threshold.}
\label{tab:app-stage1-cards}
\resizebox{\textwidth}{!}{%
\begin{tabular}{lllrrrrrrr}
\toprule
Dataset & Dim. & Label & Spread80 & CSEM80 & $\Delta^{95}$ & $\Delta^{95}$/Spread80 & SR & Supp. & Pairs \\
\midrule
SummEval & coherence & fine-grained & 2.805 & 0.111 & 0.308 & 0.110 & 0.875 & 119.000 & 136.000 \\
SummEval & consistency & coarse but usable & 4.102 & 0.493 & 1.367 & 0.333 & 0.794 & 108.000 & 136.000 \\
SummEval & fluency & coarse but usable & 2.369 & 0.253 & 0.700 & 0.295 & 0.750 & 102.000 & 136.000 \\
SummEval & relevance & fine-grained & 1.988 & 0.113 & 0.313 & 0.157 & 0.882 & 120.000 & 136.000 \\
HiTZ-BASSE & coherence & fine-grained & 5.186 & 0.313 & 0.868 & 0.167 & 0.819 & 226.000 & 276.000 \\
HiTZ-BASSE & consistency & blunt & 1.679 & 0.373 & 1.034 & 0.616 & 0.594 & 164.000 & 276.000 \\
HiTZ-BASSE & fluency & unacceptable & 1.865 & 0.752 & 2.084 & 1.118 & 0.486 & 134.000 & 276.000 \\
HiTZ-BASSE & relevance & coarse but usable & 2.128 & 0.253 & 0.701 & 0.329 & 0.757 & 209.000 & 276.000 \\
HiTZ-BASSE & 5w1h & fine-grained & 3.352 & 0.294 & 0.814 & 0.243 & 0.833 & 230.000 & 276.000 \\
HANNA & Empathy & coarse but usable & 0.903 & 0.111 & 0.307 & 0.339 & 0.855 & 47.000 & 55.000 \\
HANNA & Engagement & fine-grained & 1.242 & 0.109 & 0.302 & 0.243 & 0.873 & 48.000 & 55.000 \\
HANNA & Complexity & fine-grained & 1.851 & 0.112 & 0.309 & 0.167 & 0.873 & 48.000 & 55.000 \\
HANNA & Surprise & coarse but usable & 1.090 & 0.126 & 0.348 & 0.319 & 0.727 & 40.000 & 55.000 \\
HANNA & Relevance & coarse but usable & 0.929 & 0.111 & 0.308 & 0.332 & 0.764 & 42.000 & 55.000 \\
HANNA & Coherence & coarse but usable & 1.065 & 0.112 & 0.311 & 0.292 & 0.818 & 45.000 & 55.000 \\
\bottomrule
\end{tabular}
}
\end{table}

\begin{table}[H]
\centering
\scriptsize
\caption{Human rater and item fit summaries used in the Stage~1 benchmark audit.}
\label{tab:app-human-fit}
\resizebox{\textwidth}{!}{%
\begin{tabular}{llrrrrrrrrr}
\toprule
Dataset & Dim. & Raters & Rater $>1.5$ & Rater $<0.5$ & Rater min & Rater max & Items & Item $>1.5$ & Item $<0.5$ & Item max \\
\midrule
SummEval & coherence & 3.000 & 0 & 0 & 0.714 & 1.143 & 100.000 & 2.0\% & 0.0\% & 1.666 \\
SummEval & consistency & 3.000 & 0 & 0 & 0.583 & 0.701 & 100.000 & 9.0\% & 61.0\% & 5.085 \\
SummEval & fluency & 3.000 & 0 & 0 & 0.676 & 0.816 & 100.000 & 4.0\% & 33.0\% & 2.696 \\
SummEval & relevance & 3.000 & 0 & 0 & 0.819 & 1.065 & 100.000 & 6.0\% & 1.0\% & 1.926 \\
HiTZ-BASSE & 5w1h & 3.000 & 0 & 0 & 0.831 & 0.995 & 45.000 & 8.9\% & 8.9\% & 2.350 \\
HiTZ-BASSE & coherence & 3.000 & 0 & 0 & 0.584 & 1.196 & 45.000 & 11.1\% & 13.3\% & 2.156 \\
HiTZ-BASSE & consistency & 3.000 & 0 & 0 & 0.879 & 1.201 & 45.000 & 6.7\% & 26.7\% & 6.699 \\
HiTZ-BASSE & fluency & 3.000 & 0 & 3 & 0.303 & 0.470 & 45.000 & 4.4\% & 86.7\% & 3.586 \\
HiTZ-BASSE & relevance & 3.000 & 0 & 0 & 0.854 & 1.148 & 45.000 & 11.1\% & 17.8\% & 2.453 \\
HANNA & Coherence & 22.000 & 5 & 7 & 0.005 & 4.818 & 96.000 & 18.8\% & 2.1\% & 4.549 \\
HANNA & Complexity & 22.000 & 4 & 10 & 0.005 & 2.216 & 96.000 & 6.2\% & 1.0\% & 2.312 \\
HANNA & Empathy & 22.000 & 1 & 5 & 0.000 & 1.884 & 96.000 & 0.0\% & 2.1\% & 1.493 \\
HANNA & Engagement & 22.000 & 4 & 8 & 0.010 & 4.063 & 96.000 & 3.1\% & 1.0\% & 1.789 \\
HANNA & Relevance & 22.000 & 2 & 7 & 0.014 & 3.733 & 96.000 & 7.3\% & 4.2\% & 2.313 \\
HANNA & Surprise & 22.000 & 3 & 6 & 0.111 & 2.024 & 96.000 & 9.4\% & 4.2\% & 2.290 \\
\bottomrule
\end{tabular}
}
\end{table}

\section{Stage 2 judge diagnostics}

\begin{table}[H]
\centering
\footnotesize
\caption{Full Stage~2 judge calibration diagnostics for SummEval. Status is based on the operational outfit MNSQ interval $[0.5,1.5]$.}
\label{tab:app-stage2-summeval}
\begin{tabular}{llrrl}
\toprule
Dim. & Judge & Infit & Outfit & Status \\
\midrule
coherence & DeepSeek-v3.2 & 1.060 & 1.033 & Pass \\
coherence & Gemma-3-27B & 1.054 & 1.044 & Pass \\
coherence & llama-3.3-70b & 1.066 & 1.067 & Pass \\
coherence & qwen/qwen3-14b & 1.102 & 1.084 & Pass \\
coherence & Qwen3-Next-80B-A3B & 1.120 & 1.120 & Pass \\
coherence & GPT-OSS-120B & 1.108 & 1.132 & Pass \\
coherence & GPT-OSS-20B & 1.102 & 1.133 & Pass \\
coherence & Gemma-3-4B & 1.218 & 1.250 & Pass \\
coherence & Llama-3.2-3B & 1.223 & 1.251 & Pass \\
consistency & Gemma-3-27B & 0.884 & 0.743 & Pass \\
consistency & DeepSeek-v3.2 & 0.863 & 0.788 & Pass \\
consistency & llama-3.3-70b & 1.005 & 1.127 & Pass \\
consistency & GPT-OSS-120B & 0.938 & 1.128 & Pass \\
consistency & Qwen3-Next-80B-A3B & 1.031 & 1.201 & Pass \\
consistency & GPT-OSS-20B & 0.956 & 1.340 & Pass \\
consistency & qwen/qwen3-14b & 1.058 & 1.425 & Pass \\
consistency & Llama-3.2-3B & 1.463 & 1.700 & High \\
consistency & Gemma-3-4B & 1.341 & 1.740 & High \\
fluency & Gemma-3-27B & 1.081 & 1.104 & Pass \\
fluency & DeepSeek-v3.2 & 1.092 & 1.123 & Pass \\
fluency & Llama-3.2-3B & 1.198 & 1.250 & Pass \\
fluency & Gemma-3-4B & 1.204 & 1.254 & Pass \\
fluency & llama-3.3-70b & 1.246 & 1.435 & Pass \\
fluency & qwen/qwen3-14b & 1.310 & 1.502 & High \\
fluency & Qwen3-Next-80B-A3B & 1.232 & 1.556 & High \\
fluency & GPT-OSS-120B & 1.278 & 1.781 & High \\
fluency & GPT-OSS-20B & 1.361 & 2.019 & High \\
relevance & Gemma-3-27B & 0.967 & 0.972 & Pass \\
relevance & llama-3.3-70b & 0.999 & 0.994 & Pass \\
relevance & Qwen3-Next-80B-A3B & 1.047 & 1.057 & Pass \\
relevance & DeepSeek-v3.2 & 1.054 & 1.059 & Pass \\
relevance & Gemma-3-4B & 1.032 & 1.079 & Pass \\
relevance & qwen/qwen3-14b & 1.081 & 1.080 & Pass \\
relevance & Llama-3.2-3B & 1.079 & 1.082 & Pass \\
relevance & GPT-OSS-120B & 1.075 & 1.087 & Pass \\
relevance & GPT-OSS-20B & 1.091 & 1.097 & Pass \\
\bottomrule
\end{tabular}
\end{table}

HiTZ-BASSE Stage~2 outfit values are markedly higher than SummEval's
(up to $21.26$ on coherence, vs at most $2.02$ on SummEval).
This is not a fitting artifact: the same model and priors produce
well-behaved diagnostics on SummEval and on HiTZ-BASSE 5W1H. Outfit MNSQ is
a mean of squared standardized residuals and is therefore heavy-tailed in
the presence of any small fraction of items where the judge's score sits
many ordinal categories away from what the human-linked predictor expects;
the dimension-conditioned pattern is consistent with the
ceiling-effect asymmetry documented by Barnes et al.~\citep{barnes2025summarizationmetricsspanishbasque}.

\begin{table}[H]
\centering
\footnotesize
\caption{Full Stage~2 judge calibration diagnostics for HiTZ-BASSE. Status is based on the operational outfit MNSQ interval $[0.5,1.5]$.}
\label{tab:app-stage2-hitz_basse}
\begin{tabular}{llrrl}
\toprule
Dim. & Judge & Infit & Outfit & Status \\
\midrule
5w1h & DeepSeek-v3.2 & 1.069 & 1.079 & Pass \\
5w1h & llama-3.3-70b & 1.164 & 1.162 & Pass \\
5w1h & GPT-OSS-120B & 1.221 & 1.304 & Pass \\
5w1h & Gemma-3-27B & 1.053 & 1.305 & Pass \\
5w1h & qwen/qwen3-next-80b-a3b & 1.280 & 1.305 & Pass \\
5w1h & GPT-OSS-20B & 1.174 & 1.312 & Pass \\
5w1h & qwen/qwen3-14b & 1.264 & 1.352 & Pass \\
5w1h & Gemma-3-4B & 1.790 & 3.028 & High \\
5w1h & llama-3.2-3b & 2.398 & 18.134 & High \\
coherence & GPT-OSS-120B & 1.280 & 1.593 & High \\
coherence & Gemma-3-4B & 2.037 & 2.375 & High \\
coherence & llama-3.2-3b & 1.681 & 2.781 & High \\
coherence & qwen/qwen3-next-80b-a3b & 1.909 & 2.810 & High \\
coherence & qwen/qwen3-14b & 1.596 & 2.816 & High \\
coherence & llama-3.3-70b & 1.291 & 4.629 & High \\
coherence & GPT-OSS-20B & 1.955 & 5.057 & High \\
coherence & DeepSeek-v3.2 & 1.757 & 7.871 & High \\
coherence & Gemma-3-27B & 1.399 & 21.262 & High \\
consistency & Gemma-3-4B & 1.724 & 1.840 & High \\
consistency & GPT-OSS-120B & 1.287 & 2.516 & High \\
consistency & llama-3.2-3b & 1.506 & 2.751 & High \\
consistency & qwen/qwen3-14b & 1.282 & 3.365 & High \\
consistency & GPT-OSS-20B & 1.296 & 3.693 & High \\
consistency & qwen/qwen3-next-80b-a3b & 1.327 & 3.832 & High \\
consistency & DeepSeek-v3.2 & 1.329 & 4.614 & High \\
consistency & llama-3.3-70b & 1.095 & 6.860 & High \\
consistency & Gemma-3-27B & 1.265 & 9.616 & High \\
fluency & GPT-OSS-120B & 1.066 & 1.293 & Pass \\
fluency & qwen/qwen3-14b & 1.197 & 1.471 & Pass \\
fluency & DeepSeek-v3.2 & 1.161 & 1.493 & Pass \\
fluency & llama-3.2-3b & 1.314 & 1.518 & High \\
fluency & qwen/qwen3-next-80b-a3b & 1.118 & 1.603 & High \\
fluency & GPT-OSS-20B & 1.326 & 1.636 & High \\
fluency & llama-3.3-70b & 1.103 & 2.069 & High \\
fluency & Gemma-3-27B & 1.283 & 2.144 & High \\
fluency & Gemma-3-4B & 1.528 & 2.997 & High \\
relevance & llama-3.3-70b & 1.546 & 1.551 & High \\
relevance & llama-3.2-3b & 1.708 & 1.691 & High \\
relevance & GPT-OSS-120B & 1.526 & 1.795 & High \\
relevance & qwen/qwen3-14b & 1.676 & 1.801 & High \\
relevance & Gemma-3-4B & 1.463 & 1.958 & High \\
relevance & GPT-OSS-20B & 1.583 & 1.982 & High \\
relevance & DeepSeek-v3.2 & 1.672 & 2.192 & High \\
relevance & Gemma-3-27B & 1.740 & 3.598 & High \\
relevance & qwen/qwen3-next-80b-a3b & 1.762 & 3.814 & High \\
\bottomrule
\end{tabular}
\end{table}

\begin{table}[H]
\centering
\scriptsize
\caption{Full Stage~2 judge calibration diagnostics for HANNA. Status is based on the operational outfit MNSQ interval $[0.5,1.5]$.}
\label{tab:app-stage2-hanna}
\begin{tabular}{llrrl}
\toprule
Dim. & Judge & Infit & Outfit & Status \\
\midrule
coherence & DeepSeek-v3.2 & 0.591 & 0.703 & Pass \\
coherence & Llama-3.3-70B & 0.683 & 0.753 & Pass \\
coherence & GPT-OSS-120B & 0.781 & 0.854 & Pass \\
coherence & qwen3-14b & 0.846 & 0.863 & Pass \\
coherence & Llama-3.2-3B & 1.109 & 1.059 & Pass \\
coherence & Gemma-3-4B & 1.104 & 1.100 & Pass \\
coherence & GPT-OSS-20B & 0.843 & 1.116 & Pass \\
coherence & Gemma-3-27B & 1.018 & 1.138 & Pass \\
coherence & Qwen3-Next-80B & 0.749 & 1.464 & Pass \\
complexity & Llama-3.3-70B & 0.810 & 0.816 & Pass \\
complexity & Gemma-3-4B & 0.915 & 0.884 & Pass \\
complexity & qwen3-14b & 0.878 & 0.889 & Pass \\
complexity & GPT-OSS-120B & 0.901 & 0.890 & Pass \\
complexity & DeepSeek-v3.2 & 0.930 & 0.912 & Pass \\
complexity & GPT-OSS-20B & 0.896 & 0.957 & Pass \\
complexity & Gemma-3-27B & 1.091 & 1.106 & Pass \\
complexity & Llama-3.2-3B & 1.116 & 1.125 & Pass \\
complexity & Qwen3-Next-80B & 1.100 & 1.434 & Pass \\
empathy & DeepSeek-v3.2 & 0.828 & 0.852 & Pass \\
empathy & Llama-3.3-70B & 0.909 & 0.891 & Pass \\
empathy & Llama-3.2-3B & 0.966 & 0.907 & Pass \\
empathy & qwen3-14b & 0.934 & 0.931 & Pass \\
empathy & GPT-OSS-120B & 0.934 & 0.935 & Pass \\
empathy & GPT-OSS-20B & 0.978 & 0.978 & Pass \\
empathy & Gemma-3-4B & 1.033 & 0.999 & Pass \\
empathy & Gemma-3-27B & 1.026 & 1.003 & Pass \\
empathy & Qwen3-Next-80B & 1.076 & 1.036 & Pass \\
engagement & GPT-OSS-120B & 0.821 & 0.792 & Pass \\
engagement & Gemma-3-4B & 0.923 & 0.897 & Pass \\
engagement & GPT-OSS-20B & 0.903 & 0.904 & Pass \\
engagement & qwen3-14b & 0.887 & 0.904 & Pass \\
engagement & DeepSeek-v3.2 & 0.821 & 0.948 & Pass \\
engagement & Llama-3.3-70B & 0.932 & 0.972 & Pass \\
engagement & Gemma-3-27B & 1.077 & 1.117 & Pass \\
engagement & Llama-3.2-3B & 1.090 & 1.142 & Pass \\
engagement & Qwen3-Next-80B & 1.196 & 1.304 & Pass \\
relevance & DeepSeek-v3.2 & 0.750 & 0.764 & Pass \\
relevance & GPT-OSS-120B & 0.811 & 0.765 & Pass \\
relevance & Llama-3.3-70B & 0.806 & 0.858 & Pass \\
relevance & GPT-OSS-20B & 0.881 & 0.860 & Pass \\
relevance & qwen3-14b & 0.924 & 0.932 & Pass \\
relevance & Llama-3.2-3B & 1.063 & 1.019 & Pass \\
relevance & Qwen3-Next-80B & 0.876 & 1.021 & Pass \\
relevance & Gemma-3-4B & 1.076 & 1.082 & Pass \\
relevance & Gemma-3-27B & 1.036 & 1.091 & Pass \\
surprise & Llama-3.2-3B & 0.972 & 0.898 & Pass \\
surprise & Llama-3.3-70B & 0.953 & 0.950 & Pass \\
surprise & GPT-OSS-120B & 0.944 & 0.969 & Pass \\
surprise & Qwen3-Next-80B & 1.103 & 1.062 & Pass \\
surprise & qwen3-14b & 1.047 & 1.068 & Pass \\
surprise & Gemma-3-27B & 1.124 & 1.078 & Pass \\
surprise & Gemma-3-4B & 1.098 & 1.088 & Pass \\
surprise & GPT-OSS-20B & 1.018 & 1.103 & Pass \\
surprise & DeepSeek-v3.2 & 1.008 & 1.130 & Pass \\
\bottomrule
\end{tabular}
\end{table}

\section{Full Stage 3 metrics}

\begin{table}[H]
\centering
\scriptsize
\caption{Full Stage~3 out-of-sample judge metrics for HiTZ-BASSE. Rows are sorted by dimension and decreasing nSMF.}
\label{tab:app-stage3-hitz_basse}
\resizebox{\textwidth}{!}{%
\begin{tabular}{llrrrrrrrrrrrrr}
\toprule
Dim. & Judge & Raw $\rho$ & $\theta\rho$ & nSMF & $L_{mag}$ & $L_{dir}$ & FSR & Supp. P & Supp. R & $W_{raw}$ & Cov. & $W_{norm}$ & Cov. n & EMD \\
\midrule
5w1h & qwen/qwen3-14b & 0.930 & 0.862 & 0.694 & 0.199 & 0.107 & 0.488 & 0.898 & 0.790 & 8.622 & 1.000 & 4.233 & 1.000 & 1.506 \\
5w1h & DeepSeek-v3.2 & 0.915 & 0.859 & 0.671 & 0.206 & 0.123 & 0.558 & 0.892 & 0.850 & 6.754 & 1.000 & 31.616 & 1.000 & 1.560 \\
5w1h & GPT-OSS-20B & 0.857 & 0.798 & 0.657 & 0.221 & 0.122 & 0.279 & 0.929 & 0.678 & 5.378 & 1.000 & 3.710 & 1.000 & 1.532 \\
5w1h & GPT-OSS-120B & 0.825 & 0.787 & 0.631 & 0.203 & 0.166 & 0.465 & 0.878 & 0.618 & 4.949 & 1.000 & 4.358 & 1.000 & 1.555 \\
5w1h & qwen/qwen3-next-80b-a3b & 0.891 & 0.855 & 0.600 & 0.231 & 0.168 & 0.674 & 0.875 & 0.871 & 7.106 & 1.000 & 6.294 & 1.000 & 1.563 \\
5w1h & llama-3.3-70b & 0.869 & 0.782 & 0.548 & 0.223 & 0.229 & 0.512 & 0.899 & 0.841 & 6.475 & 1.000 & 37.331 & 1.000 & 1.598 \\
5w1h & Gemma-3-27B & 0.795 & 0.743 & 0.476 & 0.233 & 0.291 & 0.535 & 0.894 & 0.837 & 8.712 & 1.000 & 3446.413 & 1.000 & 1.594 \\
5w1h & Gemma-3-4B & 0.513 & 0.601 & 0.216 & 0.282 & 0.503 & 0.628 & 0.862 & 0.725 & 8.321 & 0.958 & 6.418 & 0.958 & 1.737 \\
5w1h & llama-3.2-3b & -0.090 & 0.352 & -0.087 & 0.423 & 0.664 & 0.442 & 0.847 & 0.451 & 9.507 & 1.000 & 11.812 & 1.000 & 1.953 \\
coherence & GPT-OSS-120B & 0.875 & 0.780 & 0.646 & 0.173 & 0.181 & 0.400 & 0.900 & 0.801 & 9.500 & 1.000 & 6.408 & 1.000 & 1.699 \\
coherence & GPT-OSS-20B & 0.684 & 0.571 & 0.271 & 0.209 & 0.520 & 0.420 & 0.895 & 0.792 & 18.711 & 1.000 & 23.457 & 0.958 & 2.087 \\
coherence & DeepSeek-v3.2 & 0.647 & 0.566 & 0.258 & 0.206 & 0.537 & 0.300 & 0.924 & 0.805 & 19.438 & 1.000 & 140.361 & 1.000 & 1.954 \\
coherence & Gemma-3-27B & 0.619 & 0.451 & 0.185 & 0.285 & 0.530 & 0.200 & 0.925 & 0.549 & 19.207 & 1.000 & 132.204 & 1.000 & 2.074 \\
coherence & qwen/qwen3-14b & 0.535 & 0.490 & 0.042 & 0.179 & 0.779 & 0.400 & 0.899 & 0.788 & 17.722 & 1.000 & 22.964 & 1.000 & 2.063 \\
coherence & qwen/qwen3-next-80b-a3b & 0.516 & 0.426 & -0.053 & 0.251 & 0.802 & 0.560 & 0.872 & 0.841 & 18.821 & 1.000 & 26.174 & 1.000 & 2.141 \\
coherence & llama-3.3-70b & 0.373 & 0.167 & -0.306 & 0.373 & 0.933 & 0.300 & 0.875 & 0.465 & 16.897 & 1.000 & 43.327 & 1.000 & 2.333 \\
coherence & Gemma-3-4B & 0.312 & 0.120 & -0.571 & 0.312 & 1.258 & 0.460 & 0.892 & 0.836 & 15.140 & 1.000 & 14.549 & 1.000 & 2.329 \\
coherence & llama-3.2-3b & 0.003 & -0.378 & -0.797 & 0.515 & 1.282 & 0.460 & 0.815 & 0.447 & 13.108 & 1.000 & 8.904 & 0.958 & 2.476 \\
consistency & GPT-OSS-120B & 0.678 & 0.602 & 0.242 & 0.394 & 0.364 & 0.344 & 0.734 & 0.506 & 5.716 & 1.000 & 4.698 & 1.000 & 0.935 \\
consistency & GPT-OSS-20B & 0.498 & 0.517 & 0.193 & 0.407 & 0.401 & 0.281 & 0.748 & 0.444 & 6.762 & 1.000 & 4.875 & 1.000 & 0.953 \\
consistency & qwen/qwen3-14b & 0.561 & 0.566 & 0.142 & 0.361 & 0.497 & 0.219 & 0.786 & 0.428 & 7.434 & 1.000 & 5.581 & 1.000 & 0.952 \\
consistency & llama-3.2-3b & 0.037 & -0.086 & -0.694 & 0.309 & 1.385 & 0.177 & 0.827 & 0.450 & 9.949 & 1.000 & 9.133 & 1.000 & 1.038 \\
consistency & llama-3.3-70b & 0.358 & 0.182 & -1.128 & 0.722 & 1.406 & 0.521 & 0.597 & 0.411 & 9.647 & 1.000 & 25.112 & 1.000 & 0.989 \\
consistency & DeepSeek-v3.2 & 0.028 & -0.111 & -1.315 & 0.458 & 1.857 & 0.396 & 0.710 & 0.517 & 9.617 & 1.000 & 8.928 & 1.000 & 1.086 \\
consistency & Gemma-3-27B & 0.108 & -0.107 & -1.869 & 0.787 & 2.082 & 0.281 & 0.748 & 0.444 & 14.367 & 0.958 & 69.381 & 0.958 & 1.056 \\
consistency & Gemma-3-4B & -0.262 & -0.396 & -2.033 & 0.483 & 2.550 & 0.656 & 0.670 & 0.711 & 9.683 & 1.000 & 10.562 & 1.000 & 1.187 \\
consistency & qwen/qwen3-next-80b-a3b & -0.115 & -0.153 & -2.096 & 0.457 & 2.639 & 0.521 & 0.701 & 0.650 & 10.403 & 0.958 & 12.911 & 0.958 & 1.206 \\
fluency & llama-3.2-3b & 0.228 & 0.179 & -0.108 & 0.536 & 0.571 & 0.482 & 0.505 & 0.346 & 10.195 & 1.000 & 11.133 & 1.000 & 0.411 \\
fluency & GPT-OSS-120B & 0.226 & 0.201 & -0.475 & 0.430 & 1.046 & 0.614 & 0.609 & 0.673 & 12.174 & 1.000 & 10.543 & 1.000 & 0.433 \\
fluency & qwen/qwen3-14b & 0.139 & 0.106 & -0.623 & 0.450 & 1.173 & 0.395 & 0.628 & 0.469 & 12.762 & 1.000 & 17.816 & 1.000 & 0.456 \\
fluency & qwen/qwen3-next-80b-a3b & 0.284 & 0.185 & -0.697 & 0.705 & 0.992 & 0.412 & 0.647 & 0.531 & 17.917 & 1.000 & 32.178 & 0.958 & 0.466 \\
fluency & GPT-OSS-20B & 0.065 & 0.063 & -0.749 & 0.396 & 1.352 & 0.632 & 0.574 & 0.599 & 12.158 & 1.000 & 11.803 & 1.000 & 0.438 \\
fluency & llama-3.3-70b & -0.004 & -0.085 & -1.081 & 0.433 & 1.648 & 0.474 & 0.614 & 0.531 & 19.311 & 1.000 & 30.578 & 1.000 & 0.455 \\
fluency & DeepSeek-v3.2 & 0.131 & 0.043 & -1.309 & 0.565 & 1.744 & 0.579 & 0.614 & 0.648 & 13.572 & 1.000 & 24.143 & 1.000 & 0.482 \\
fluency & Gemma-3-4B & -0.259 & -0.233 & -1.754 & 0.498 & 2.256 & 0.711 & 0.585 & 0.704 & 12.648 & 1.000 & 20.144 & 1.000 & 0.485 \\
fluency & Gemma-3-27B & -0.119 & -0.172 & -1.919 & 0.497 & 2.423 & 0.553 & 0.661 & 0.759 & 19.995 & 1.000 & 34.796 & 1.000 & 0.512 \\
relevance & GPT-OSS-20B & 0.672 & 0.631 & 0.198 & 0.373 & 0.429 & 0.631 & 0.766 & 0.635 & 3.947 & 0.958 & 4.440 & 0.958 & 1.592 \\
relevance & GPT-OSS-120B & 0.581 & 0.412 & -0.134 & 0.496 & 0.638 & 0.523 & 0.779 & 0.569 & 3.988 & 1.000 & 4.154 & 0.958 & 1.653 \\
relevance & llama-3.3-70b & 0.604 & 0.458 & -0.344 & 0.458 & 0.885 & 0.600 & 0.786 & 0.678 & 7.153 & 0.958 & 6.110 & 0.958 & 1.671 \\
relevance & DeepSeek-v3.2 & 0.266 & 0.203 & -0.873 & 0.516 & 1.357 & 0.692 & 0.750 & 0.640 & 12.222 & 1.000 & 14.386 & 1.000 & 1.818 \\
relevance & Gemma-3-4B & 0.269 & 0.161 & -1.055 & 0.630 & 1.425 & 0.723 & 0.751 & 0.673 & 6.435 & 0.958 & 8.220 & 0.958 & 1.836 \\
relevance & qwen/qwen3-14b & 0.109 & -0.050 & -1.074 & 0.491 & 1.582 & 0.431 & 0.796 & 0.517 & 9.537 & 1.000 & 9.006 & 1.000 & 1.814 \\
relevance & llama-3.2-3b & -0.471 & -0.556 & -1.514 & 0.421 & 2.093 & 0.508 & 0.786 & 0.573 & 6.560 & 1.000 & 4.656 & 1.000 & 1.857 \\
relevance & Gemma-3-27B & 0.051 & -0.053 & -1.916 & 0.677 & 2.239 & 0.708 & 0.758 & 0.682 & 14.360 & 1.000 & 32.022 & 1.000 & 1.997 \\
relevance & qwen/qwen3-next-80b-a3b & 0.042 & -0.033 & -2.280 & 0.788 & 2.492 & 0.677 & 0.754 & 0.640 & 13.461 & 1.000 & 50.659 & 1.000 & 2.115 \\
\bottomrule
\end{tabular}
}
\end{table}

\begin{table}[H]
\centering
\scriptsize
\caption{Full Stage~3 out-of-sample judge metrics for SummEval. Rows are sorted by dimension and decreasing nSMF.}
\label{tab:app-stage3-summeval}
\resizebox{\textwidth}{!}{%
\begin{tabular}{llrrrrrrrrrrrrr}
\toprule
Dim. & Judge & Raw $\rho$ & $\theta\rho$ & nSMF & $L_{mag}$ & $L_{dir}$ & FSR & Supp. P & Supp. R & $W_{raw}$ & Cov. & $W_{norm}$ & Cov. n & EMD \\
\midrule
coherence & GPT-OSS-20B & 0.814 & 0.775 & 0.689 & 0.132 & 0.179 & 0.118 & 0.981 & 0.882 & 4.039 & 1.000 & 3.383 & 1.000 & 1.225 \\
coherence & qwen/qwen3-14b & 0.883 & 0.836 & 0.684 & 0.163 & 0.153 & 0.412 & 0.936 & 0.857 & 3.851 & 0.941 & 3.215 & 1.000 & 1.221 \\
coherence & Gemma-3-27B & 0.828 & 0.826 & 0.589 & 0.177 & 0.235 & 0.412 & 0.938 & 0.882 & 5.168 & 0.941 & 5.046 & 0.941 & 1.239 \\
coherence & llama-3.3-70b & 0.861 & 0.833 & 0.582 & 0.198 & 0.220 & 0.471 & 0.929 & 0.882 & 4.944 & 0.941 & 4.481 & 0.941 & 1.234 \\
coherence & GPT-OSS-120B & 0.846 & 0.814 & 0.563 & 0.190 & 0.248 & 0.353 & 0.945 & 0.874 & 5.153 & 0.941 & 4.154 & 0.941 & 1.253 \\
coherence & Gemma-3-4B & 0.694 & 0.623 & 0.392 & 0.296 & 0.312 & 0.647 & 0.895 & 0.790 & 4.299 & 0.941 & 4.099 & 0.941 & 1.280 \\
coherence & Llama-3.2-3B & 0.541 & 0.522 & 0.378 & 0.285 & 0.337 & 0.706 & 0.882 & 0.756 & 3.029 & 1.000 & 3.113 & 1.000 & 1.275 \\
coherence & DeepSeek-v3.2 & 0.794 & 0.772 & 0.346 & 0.341 & 0.314 & 0.412 & 0.937 & 0.874 & 5.077 & 0.941 & 4.652 & 0.941 & 1.283 \\
coherence & Qwen3-Next-80B-A3B & 0.758 & 0.730 & 0.325 & 0.293 & 0.383 & 0.529 & 0.919 & 0.857 & 8.074 & 1.000 & 6.796 & 1.000 & 1.318 \\
consistency & Gemma-3-4B & 0.921 & 0.946 & 0.855 & 0.118 & 0.026 & 0.500 & 0.876 & 0.836 & 2.766 & 1.000 & 3.874 & 1.000 & 0.280 \\
consistency & Gemma-3-27B & 0.944 & 0.912 & 0.855 & 0.113 & 0.032 & 0.308 & 0.914 & 0.773 & 3.253 & 1.000 & 3.035 & 1.000 & 0.272 \\
consistency & GPT-OSS-120B & 0.920 & 0.914 & 0.847 & 0.113 & 0.040 & 0.423 & 0.885 & 0.773 & 2.479 & 1.000 & 2.194 & 1.000 & 0.271 \\
consistency & DeepSeek-v3.2 & 0.934 & 0.941 & 0.817 & 0.148 & 0.035 & 0.500 & 0.876 & 0.836 & 7.189 & 1.000 & 2.729 & 1.000 & 0.271 \\
consistency & GPT-OSS-20B & 0.926 & 0.855 & 0.803 & 0.142 & 0.056 & 0.269 & 0.923 & 0.764 & 3.674 & 1.000 & 3.576 & 1.000 & 0.272 \\
consistency & llama-3.3-70b & 0.812 & 0.770 & 0.784 & 0.133 & 0.082 & 0.577 & 0.857 & 0.818 & 3.534 & 1.000 & 3.520 & 1.000 & 0.269 \\
consistency & Qwen3-Next-80B-A3B & 0.811 & 0.814 & 0.766 & 0.124 & 0.110 & 0.692 & 0.835 & 0.827 & 3.351 & 1.000 & 3.426 & 1.000 & 0.272 \\
consistency & qwen/qwen3-14b & 0.870 & 0.816 & 0.749 & 0.151 & 0.100 & 0.692 & 0.822 & 0.755 & 3.616 & 1.000 & 3.745 & 1.000 & 0.271 \\
consistency & Llama-3.2-3B & 0.841 & 0.814 & 0.716 & 0.202 & 0.082 & 0.615 & 0.853 & 0.845 & 3.905 & 1.000 & 3.835 & 1.000 & 0.265 \\
fluency & Gemma-3-4B & 0.817 & 0.819 & 0.761 & 0.130 & 0.109 & 0.515 & 0.837 & 0.845 & 1.835 & 0.941 & 1.780 & 0.941 & 0.382 \\
fluency & DeepSeek-v3.2 & 0.700 & 0.706 & 0.587 & 0.216 & 0.198 & 0.485 & 0.838 & 0.806 & 3.336 & 1.000 & 3.474 & 1.000 & 0.396 \\
fluency & Llama-3.2-3B & 0.670 & 0.637 & 0.520 & 0.224 & 0.256 & 0.788 & 0.770 & 0.845 & 2.486 & 1.000 & 2.700 & 1.000 & 0.384 \\
fluency & Gemma-3-27B & 0.644 & 0.662 & 0.251 & 0.357 & 0.392 & 0.667 & 0.807 & 0.893 & 6.087 & 1.000 & 5.680 & 1.000 & 0.413 \\
fluency & Qwen3-Next-80B-A3B & 0.405 & 0.441 & 0.055 & 0.331 & 0.615 & 0.424 & 0.865 & 0.874 & 5.354 & 1.000 & 4.624 & 1.000 & 0.397 \\
fluency & llama-3.3-70b & 0.484 & 0.483 & -0.266 & 0.418 & 0.848 & 0.606 & 0.823 & 0.903 & 7.002 & 1.000 & 7.114 & 1.000 & 0.417 \\
fluency & qwen/qwen3-14b & 0.447 & 0.429 & -0.541 & 0.343 & 1.199 & 0.636 & 0.814 & 0.893 & 8.509 & 1.000 & 7.495 & 1.000 & 0.403 \\
fluency & GPT-OSS-120B & 0.354 & 0.400 & -0.648 & 0.431 & 1.217 & 0.455 & 0.850 & 0.825 & 8.337 & 0.941 & 8.137 & 1.000 & 0.410 \\
fluency & GPT-OSS-20B & 0.241 & 0.260 & -0.901 & 0.531 & 1.370 & 0.636 & 0.796 & 0.796 & 9.519 & 1.000 & 7.822 & 1.000 & 0.417 \\
relevance & Gemma-3-27B & 0.897 & 0.887 & 0.746 & 0.207 & 0.047 & 0.375 & 0.946 & 0.883 & 3.767 & 1.000 & 3.615 & 0.941 & 1.280 \\
relevance & llama-3.3-70b & 0.918 & 0.882 & 0.745 & 0.211 & 0.044 & 0.312 & 0.953 & 0.850 & 3.703 & 1.000 & 3.570 & 1.000 & 1.282 \\
relevance & DeepSeek-v3.2 & 0.951 & 0.936 & 0.739 & 0.240 & 0.021 & 0.375 & 0.941 & 0.800 & 3.566 & 1.000 & 3.334 & 1.000 & 1.281 \\
relevance & qwen/qwen3-14b & 0.880 & 0.868 & 0.709 & 0.219 & 0.071 & 0.562 & 0.917 & 0.825 & 3.417 & 1.000 & 3.095 & 1.000 & 1.275 \\
relevance & Qwen3-Next-80B-A3B & 0.933 & 0.929 & 0.697 & 0.274 & 0.029 & 0.438 & 0.935 & 0.842 & 5.338 & 1.000 & 4.516 & 1.000 & 1.318 \\
relevance & GPT-OSS-20B & 0.858 & 0.809 & 0.642 & 0.253 & 0.104 & 0.312 & 0.953 & 0.850 & 2.773 & 1.000 & 2.622 & 1.000 & 1.283 \\
relevance & GPT-OSS-120B & 0.830 & 0.814 & 0.545 & 0.296 & 0.158 & 0.375 & 0.946 & 0.875 & 4.051 & 1.000 & 3.705 & 1.000 & 1.310 \\
relevance & Llama-3.2-3B & 0.809 & 0.767 & 0.545 & 0.298 & 0.157 & 0.375 & 0.935 & 0.717 & 2.234 & 1.000 & 2.306 & 1.000 & 1.296 \\
relevance & Gemma-3-4B & 0.676 & 0.593 & 0.141 & 0.378 & 0.481 & 0.500 & 0.929 & 0.867 & 2.510 & 0.941 & 2.726 & 1.000 & 1.343 \\
\bottomrule
\end{tabular}
}
\end{table}

\begin{table}[H]
\centering
\scriptsize
\caption{Full Stage~3 out-of-sample judge metrics for HANNA. Rows are sorted by dimension and decreasing nSMF.}
\label{tab:app-stage3-hanna}
\resizebox{\textwidth}{!}{%
\begin{tabular}{llrrrrrrrrrrrrr}
\toprule
Dim. & Judge & Raw $\rho$ & $\theta\rho$ & nSMF & $L_{mag}$ & $L_{dir}$ & FSR & Supp. P & Supp. R & $W_{raw}$ & Cov. & $W_{norm}$ & Cov. n & EMD \\
\midrule
coherence & Gemma-3-4B & 0.809 & 0.764 & 0.723 & 0.208 & 0.069 & 0.636 & 0.848 & 0.886 & 2.814 & 1.000 & 3.196 & 1.000 & 1.324 \\
coherence & qwen3-14b & 0.738 & 0.809 & 0.705 & 0.209 & 0.086 & 0.727 & 0.822 & 0.841 & 4.889 & 1.000 & 5.384 & 1.000 & 1.320 \\
coherence & DeepSeek-v3.2 & 0.727 & 0.800 & 0.576 & 0.271 & 0.153 & 0.182 & 0.951 & 0.886 & 7.097 & 1.000 & 4.784 & 1.000 & 1.351 \\
coherence & Llama-3.3-70B & 0.582 & 0.727 & 0.247 & 0.470 & 0.283 & 0.727 & 0.837 & 0.932 & 5.033 & 1.000 & 6.131 & 1.000 & 1.457 \\
coherence & Gemma-3-27B & 0.318 & 0.509 & 0.234 & 0.301 & 0.466 & 0.727 & 0.822 & 0.841 & 3.558 & 1.000 & 3.295 & 1.000 & 1.371 \\
coherence & GPT-OSS-120B & 0.497 & 0.545 & 0.116 & 0.348 & 0.536 & 0.545 & 0.870 & 0.909 & 3.848 & 1.000 & 5.077 & 1.000 & 1.426 \\
coherence & GPT-OSS-20B & 0.333 & 0.691 & 0.029 & 0.599 & 0.371 & 0.727 & 0.810 & 0.773 & 6.705 & 0.909 & 4.139 & 1.000 & 1.518 \\
coherence & Qwen3-Next-80B & 0.178 & 0.336 & -0.745 & 0.600 & 1.146 & 0.636 & 0.857 & 0.955 & 10.252 & 0.909 & 11.664 & 1.000 & 1.762 \\
coherence & Llama-3.2-3B & 0.455 & 0.345 & -0.825 & 0.297 & 1.528 & 0.000 & 1.000 & 0.886 & 8.934 & 1.000 & 7.298 & 1.000 & 1.577 \\
complexity & GPT-OSS-20B & 0.943 & 0.936 & 0.855 & 0.119 & 0.026 & 0.429 & 0.933 & 0.875 & 2.106 & 1.000 & 1.671 & 1.000 & 1.329 \\
complexity & Llama-3.3-70B & 0.845 & 0.809 & 0.806 & 0.149 & 0.045 & 0.429 & 0.932 & 0.854 & 2.730 & 1.000 & 2.474 & 1.000 & 1.341 \\
complexity & DeepSeek-v3.2 & 0.945 & 0.873 & 0.801 & 0.178 & 0.022 & 0.571 & 0.911 & 0.854 & 2.071 & 0.909 & 1.852 & 0.909 & 1.315 \\
complexity & qwen3-14b & 0.808 & 0.745 & 0.756 & 0.158 & 0.086 & 0.714 & 0.894 & 0.875 & 2.451 & 1.000 & 2.407 & 1.000 & 1.348 \\
complexity & GPT-OSS-120B & 0.863 & 0.791 & 0.744 & 0.186 & 0.071 & 0.429 & 0.930 & 0.833 & 2.942 & 1.000 & 2.883 & 1.000 & 1.344 \\
complexity & Gemma-3-27B & 0.804 & 0.827 & 0.678 & 0.191 & 0.131 & 0.286 & 0.950 & 0.792 & 3.098 & 1.000 & 3.001 & 1.000 & 1.359 \\
complexity & Llama-3.2-3B & 0.849 & 0.791 & 0.646 & 0.230 & 0.124 & 0.429 & 0.935 & 0.896 & 2.671 & 1.000 & 2.887 & 1.000 & 1.381 \\
complexity & Gemma-3-4B & 0.719 & 0.718 & 0.531 & 0.341 & 0.128 & 0.714 & 0.886 & 0.812 & 3.429 & 1.000 & 3.118 & 1.000 & 1.428 \\
complexity & Qwen3-Next-80B & 0.717 & 0.582 & 0.127 & 0.441 & 0.432 & 0.571 & 0.909 & 0.833 & 4.924 & 1.000 & 5.740 & 1.000 & 1.514 \\
empathy & GPT-OSS-20B & 0.900 & 0.809 & 0.815 & 0.151 & 0.034 & 0.250 & 0.949 & 0.787 & 1.216 & 1.000 & 1.208 & 1.000 & 1.287 \\
empathy & qwen3-14b & 0.809 & 0.809 & 0.587 & 0.296 & 0.117 & 0.750 & 0.872 & 0.872 & 1.996 & 1.000 & 1.929 & 1.000 & 1.294 \\
empathy & GPT-OSS-120B & 0.802 & 0.736 & 0.570 & 0.325 & 0.105 & 0.750 & 0.857 & 0.766 & 4.520 & 1.000 & 4.353 & 1.000 & 1.318 \\
empathy & Llama-3.3-70B & 0.791 & 0.773 & 0.488 & 0.383 & 0.128 & 0.750 & 0.870 & 0.851 & 4.528 & 1.000 & 3.603 & 1.000 & 1.341 \\
empathy & DeepSeek-v3.2 & 0.755 & 0.782 & 0.442 & 0.413 & 0.145 & 0.500 & 0.895 & 0.723 & 5.553 & 1.000 & 4.245 & 1.000 & 1.333 \\
empathy & Llama-3.2-3B & 0.936 & 0.773 & 0.393 & 0.463 & 0.144 & 0.750 & 0.812 & 0.553 & 2.738 & 1.000 & 2.592 & 1.000 & 1.318 \\
empathy & Gemma-3-4B & 0.405 & 0.273 & 0.382 & 0.386 & 0.232 & 0.125 & 0.963 & 0.553 & 2.302 & 1.000 & 2.556 & 1.000 & 1.354 \\
empathy & Gemma-3-27B & 0.555 & 0.536 & 0.142 & 0.269 & 0.589 & 0.625 & 0.878 & 0.766 & 3.341 & 0.909 & 3.253 & 0.909 & 1.318 \\
empathy & Qwen3-Next-80B & 0.418 & 0.345 & -0.755 & 0.401 & 1.353 & 0.750 & 0.864 & 0.809 & 5.685 & 1.000 & 5.810 & 0.909 & 1.469 \\
engagement & Gemma-3-4B & 0.909 & 0.882 & 0.838 & 0.136 & 0.027 & 0.286 & 0.952 & 0.833 & 2.000 & 1.000 & 2.158 & 1.000 & 1.235 \\
engagement & Llama-3.2-3B & 0.945 & 0.891 & 0.757 & 0.194 & 0.048 & 0.286 & 0.947 & 0.750 & 2.437 & 1.000 & 2.533 & 1.000 & 1.267 \\
engagement & GPT-OSS-20B & 0.855 & 0.836 & 0.750 & 0.194 & 0.057 & 0.714 & 0.889 & 0.833 & 1.903 & 1.000 & 1.743 & 1.000 & 1.256 \\
engagement & GPT-OSS-120B & 0.791 & 0.745 & 0.531 & 0.302 & 0.167 & 0.571 & 0.907 & 0.812 & 4.640 & 1.000 & 5.890 & 1.000 & 1.338 \\
engagement & Llama-3.3-70B & 0.709 & 0.764 & 0.489 & 0.360 & 0.151 & 0.857 & 0.878 & 0.896 & 6.851 & 1.000 & 6.590 & 0.909 & 1.344 \\
engagement & qwen3-14b & 0.764 & 0.764 & 0.478 & 0.326 & 0.196 & 0.857 & 0.870 & 0.833 & 5.363 & 1.000 & 5.261 & 1.000 & 1.348 \\
engagement & Gemma-3-27B & 0.764 & 0.764 & 0.408 & 0.296 & 0.296 & 0.571 & 0.905 & 0.792 & 3.996 & 1.000 & 3.850 & 1.000 & 1.313 \\
engagement & DeepSeek-v3.2 & 0.700 & 0.700 & 0.377 & 0.357 & 0.266 & 0.571 & 0.913 & 0.875 & 5.514 & 1.000 & 4.470 & 1.000 & 1.378 \\
engagement & Qwen3-Next-80B & 0.405 & 0.245 & -0.388 & 0.254 & 1.135 & 0.714 & 0.881 & 0.771 & 6.255 & 1.000 & 7.990 & 1.000 & 1.475 \\
relevance & qwen3-14b & 0.729 & 0.782 & 0.862 & 0.093 & 0.044 & 0.500 & 0.800 & 0.683 & 2.645 & 1.000 & 2.410 & 1.000 & 1.064 \\
relevance & GPT-OSS-20B & 0.653 & 0.691 & 0.821 & 0.072 & 0.108 & 0.214 & 0.906 & 0.707 & 1.475 & 1.000 & 1.656 & 1.000 & 1.065 \\
relevance & GPT-OSS-120B & 0.582 & 0.600 & 0.747 & 0.131 & 0.121 & 0.357 & 0.868 & 0.805 & 3.655 & 1.000 & 3.461 & 1.000 & 1.078 \\
relevance & DeepSeek-v3.2 & 0.464 & 0.600 & 0.719 & 0.145 & 0.136 & 0.429 & 0.833 & 0.732 & 5.172 & 1.000 & 4.198 & 1.000 & 1.084 \\
relevance & Llama-3.3-70B & 0.400 & 0.618 & 0.668 & 0.202 & 0.130 & 0.500 & 0.800 & 0.683 & 4.137 & 1.000 & 3.754 & 1.000 & 1.086 \\
relevance & Gemma-3-4B & 0.533 & 0.436 & 0.630 & 0.185 & 0.185 & 0.786 & 0.732 & 0.732 & 1.941 & 1.000 & 2.032 & 0.909 & 1.092 \\
relevance & Llama-3.2-3B & 0.627 & 0.545 & 0.617 & 0.200 & 0.184 & 0.714 & 0.744 & 0.707 & 1.558 & 1.000 & 1.815 & 0.909 & 1.100 \\
relevance & Gemma-3-27B & 0.278 & 0.245 & 0.349 & 0.213 & 0.438 & 0.714 & 0.750 & 0.732 & 2.119 & 1.000 & 1.986 & 1.000 & 1.107 \\
relevance & Qwen3-Next-80B & 0.027 & -0.073 & -0.367 & 0.508 & 0.859 & 0.786 & 0.750 & 0.805 & 5.411 & 1.000 & 4.210 & 1.000 & 1.191 \\
surprise & Gemma-3-4B & 0.621 & 0.518 & 0.528 & 0.333 & 0.140 & 0.133 & 0.939 & 0.775 & 2.879 & 1.000 & 3.259 & 1.000 & 1.141 \\
surprise & GPT-OSS-20B & 0.834 & 0.773 & 0.523 & 0.317 & 0.160 & 0.267 & 0.895 & 0.850 & 2.423 & 1.000 & 1.757 & 1.000 & 1.059 \\
surprise & Llama-3.3-70B & 0.727 & 0.709 & 0.361 & 0.458 & 0.182 & 0.600 & 0.795 & 0.875 & 3.211 & 1.000 & 2.831 & 1.000 & 1.125 \\
surprise & qwen3-14b & 0.727 & 0.700 & 0.338 & 0.385 & 0.277 & 0.467 & 0.800 & 0.700 & 2.326 & 1.000 & 2.192 & 1.000 & 1.122 \\
surprise & Llama-3.2-3B & 0.882 & 0.655 & 0.308 & 0.501 & 0.191 & 0.400 & 0.800 & 0.600 & 3.501 & 1.000 & 3.608 & 1.000 & 1.149 \\
surprise & GPT-OSS-120B & 0.615 & 0.636 & 0.245 & 0.308 & 0.447 & 0.467 & 0.816 & 0.775 & 3.218 & 1.000 & 3.659 & 1.000 & 1.101 \\
surprise & DeepSeek-v3.2 & 0.373 & 0.364 & -0.453 & 0.569 & 0.884 & 0.800 & 0.733 & 0.825 & 3.676 & 1.000 & 3.608 & 1.000 & 1.187 \\
surprise & Qwen3-Next-80B & 0.482 & 0.445 & -0.540 & 0.472 & 1.068 & 0.533 & 0.810 & 0.850 & 4.814 & 1.000 & 5.489 & 1.000 & 1.257 \\
surprise & Gemma-3-27B & 0.436 & 0.291 & -0.817 & 0.442 & 1.375 & 0.667 & 0.787 & 0.925 & 5.785 & 1.000 & 4.844 & 1.000 & 1.204 \\
\bottomrule
\end{tabular}
}
\end{table}

\begin{table}[H]
\centering
\footnotesize
\caption{Full distributional fidelity results for HiTZ-BASSE. $\Delta$ is raw EMD minus calibrated EMD; positive values indicate improvement.}
\label{tab:app-distributional-hitz_basse}
\begin{tabular}{llrrrl}
\toprule
Dim. & Judge & Raw EMD & Cal. EMD & $\Delta$ & Improved \\
\midrule
5w1h & GPT-OSS-120B & 2.499 & 1.555 & 0.944 & Yes \\
5w1h & GPT-OSS-20B & 2.002 & 1.532 & 0.470 & Yes \\
5w1h & qwen/qwen3-next-80b-a3b & 1.892 & 1.563 & 0.329 & Yes \\
5w1h & Gemma-3-4B & 2.055 & 1.737 & 0.318 & Yes \\
5w1h & llama-3.2-3b & 2.263 & 1.953 & 0.310 & Yes \\
5w1h & qwen/qwen3-14b & 1.538 & 1.506 & 0.032 & Yes \\
5w1h & DeepSeek-v3.2 & 1.573 & 1.560 & 0.014 & Yes \\
5w1h & Gemma-3-27B & 1.564 & 1.594 & -0.031 & No \\
5w1h & llama-3.3-70b & 1.484 & 1.598 & -0.114 & No \\
coherence & Gemma-3-4B & 2.934 & 2.329 & 0.605 & Yes \\
coherence & Gemma-3-27B & 2.148 & 2.074 & 0.073 & Yes \\
coherence & DeepSeek-v3.2 & 1.847 & 1.954 & -0.107 & No \\
coherence & llama-3.2-3b & 2.315 & 2.476 & -0.161 & No \\
coherence & qwen/qwen3-next-80b-a3b & 1.959 & 2.141 & -0.182 & No \\
coherence & GPT-OSS-120B & 1.501 & 1.699 & -0.198 & No \\
coherence & qwen/qwen3-14b & 1.842 & 2.063 & -0.221 & No \\
coherence & llama-3.3-70b & 2.102 & 2.333 & -0.231 & No \\
coherence & GPT-OSS-20B & 1.843 & 2.087 & -0.244 & No \\
consistency & Gemma-3-4B & 3.226 & 1.187 & 2.039 & Yes \\
consistency & llama-3.2-3b & 1.284 & 1.038 & 0.246 & Yes \\
consistency & qwen/qwen3-14b & 0.837 & 0.952 & -0.115 & No \\
consistency & GPT-OSS-120B & 0.793 & 0.935 & -0.142 & No \\
consistency & qwen/qwen3-next-80b-a3b & 1.063 & 1.206 & -0.143 & No \\
consistency & GPT-OSS-20B & 0.793 & 0.953 & -0.160 & No \\
consistency & DeepSeek-v3.2 & 0.901 & 1.086 & -0.185 & No \\
consistency & Gemma-3-27B & 0.843 & 1.056 & -0.212 & No \\
consistency & llama-3.3-70b & 0.744 & 0.989 & -0.245 & No \\
fluency & llama-3.2-3b & 0.706 & 0.411 & 0.295 & Yes \\
fluency & GPT-OSS-20B & 0.697 & 0.438 & 0.260 & Yes \\
fluency & Gemma-3-4B & 0.731 & 0.485 & 0.246 & Yes \\
fluency & GPT-OSS-120B & 0.603 & 0.433 & 0.170 & Yes \\
fluency & qwen/qwen3-14b & 0.448 & 0.456 & -0.008 & No \\
fluency & Gemma-3-27B & 0.504 & 0.512 & -0.009 & No \\
fluency & DeepSeek-v3.2 & 0.433 & 0.482 & -0.049 & No \\
fluency & llama-3.3-70b & 0.378 & 0.455 & -0.077 & No \\
fluency & qwen/qwen3-next-80b-a3b & 0.344 & 0.466 & -0.121 & No \\
relevance & Gemma-3-4B & 2.181 & 1.836 & 0.345 & Yes \\
relevance & qwen/qwen3-next-80b-a3b & 2.368 & 2.115 & 0.252 & Yes \\
relevance & GPT-OSS-20B & 1.783 & 1.592 & 0.191 & Yes \\
relevance & qwen/qwen3-14b & 1.956 & 1.814 & 0.142 & Yes \\
relevance & GPT-OSS-120B & 1.784 & 1.653 & 0.131 & Yes \\
relevance & DeepSeek-v3.2 & 1.928 & 1.818 & 0.110 & Yes \\
relevance & Gemma-3-27B & 2.090 & 1.997 & 0.093 & Yes \\
relevance & llama-3.2-3b & 1.949 & 1.857 & 0.092 & Yes \\
relevance & llama-3.3-70b & 1.694 & 1.671 & 0.023 & Yes \\
\bottomrule
\end{tabular}
\end{table}

\begin{table}[H]
\centering
\footnotesize
\caption{Full distributional fidelity results for SummEval. $\Delta$ is raw EMD minus calibrated EMD; positive values indicate improvement.}
\label{tab:app-distributional-summeval}
\begin{tabular}{llrrrl}
\toprule
Dim. & Judge & Raw EMD & Cal. EMD & $\Delta$ & Improved \\
\midrule
coherence & Llama-3.2-3B & 1.973 & 1.275 & 0.698 & Yes \\
coherence & Qwen3-Next-80B-A3B & 2.016 & 1.318 & 0.698 & Yes \\
coherence & DeepSeek-v3.2 & 1.605 & 1.283 & 0.323 & Yes \\
coherence & llama-3.3-70b & 1.495 & 1.234 & 0.261 & Yes \\
coherence & Gemma-3-4B & 1.519 & 1.280 & 0.239 & Yes \\
coherence & qwen/qwen3-14b & 1.429 & 1.221 & 0.208 & Yes \\
coherence & GPT-OSS-20B & 1.409 & 1.225 & 0.184 & Yes \\
coherence & GPT-OSS-120B & 1.428 & 1.253 & 0.175 & Yes \\
coherence & Gemma-3-27B & 1.347 & 1.239 & 0.108 & Yes \\
consistency & Llama-3.2-3B & 1.431 & 0.265 & 1.166 & Yes \\
consistency & Qwen3-Next-80B-A3B & 0.458 & 0.272 & 0.186 & Yes \\
consistency & GPT-OSS-120B & 0.329 & 0.271 & 0.058 & Yes \\
consistency & DeepSeek-v3.2 & 0.302 & 0.271 & 0.031 & Yes \\
consistency & llama-3.3-70b & 0.280 & 0.269 & 0.012 & Yes \\
consistency & qwen/qwen3-14b & 0.272 & 0.271 & 0.001 & Yes \\
consistency & Gemma-3-4B & 0.275 & 0.280 & -0.005 & No \\
consistency & GPT-OSS-20B & 0.232 & 0.272 & -0.040 & No \\
consistency & Gemma-3-27B & 0.192 & 0.272 & -0.080 & No \\
fluency & GPT-OSS-120B & 2.754 & 0.410 & 2.345 & Yes \\
fluency & GPT-OSS-20B & 2.722 & 0.417 & 2.305 & Yes \\
fluency & Qwen3-Next-80B-A3B & 2.348 & 0.397 & 1.952 & Yes \\
fluency & llama-3.3-70b & 2.226 & 0.417 & 1.809 & Yes \\
fluency & Llama-3.2-3B & 2.133 & 0.384 & 1.750 & Yes \\
fluency & qwen/qwen3-14b & 1.769 & 0.403 & 1.367 & Yes \\
fluency & Gemma-3-27B & 1.229 & 0.413 & 0.815 & Yes \\
fluency & Gemma-3-4B & 1.074 & 0.382 & 0.692 & Yes \\
fluency & DeepSeek-v3.2 & 1.061 & 0.396 & 0.664 & Yes \\
relevance & GPT-OSS-120B & 2.752 & 1.310 & 1.442 & Yes \\
relevance & DeepSeek-v3.2 & 2.442 & 1.281 & 1.161 & Yes \\
relevance & GPT-OSS-20B & 2.316 & 1.283 & 1.032 & Yes \\
relevance & Qwen3-Next-80B-A3B & 2.337 & 1.318 & 1.019 & Yes \\
relevance & qwen/qwen3-14b & 2.279 & 1.275 & 1.003 & Yes \\
relevance & Llama-3.2-3B & 2.029 & 1.296 & 0.733 & Yes \\
relevance & llama-3.3-70b & 1.889 & 1.282 & 0.607 & Yes \\
relevance & Gemma-3-4B & 1.765 & 1.343 & 0.421 & Yes \\
relevance & Gemma-3-27B & 1.534 & 1.280 & 0.253 & Yes \\
\bottomrule
\end{tabular}
\end{table}

\begin{table}[H]
\centering
\scriptsize
\caption{Full distributional fidelity results for HANNA. $\Delta$ is raw EMD minus calibrated EMD; positive values indicate improvement. Judge-level values are unweighted means across held-out systems with finite EMD pairs.}
\label{tab:app-distributional-hanna}
\begin{tabular}{llrrrl}
\toprule
Dim. & Judge & Raw EMD & Cal. EMD & $\Delta$ & Improved \\
\midrule
coherence & GPT-OSS-20B & 3.485 & 1.518 & 1.967 & Yes \\
coherence & Qwen3-Next-80B & 3.436 & 1.762 & 1.673 & Yes \\
coherence & GPT-OSS-120B & 3.034 & 1.426 & 1.608 & Yes \\
coherence & Llama-3.3-70B & 2.841 & 1.457 & 1.384 & Yes \\
coherence & DeepSeek-v3.2 & 2.732 & 1.351 & 1.380 & Yes \\
coherence & qwen3-14b & 2.461 & 1.320 & 1.141 & Yes \\
coherence & Gemma-3-27B & 2.373 & 1.371 & 1.002 & Yes \\
coherence & Llama-3.2-3B & 2.417 & 1.577 & 0.841 & Yes \\
coherence & Gemma-3-4B & 2.105 & 1.324 & 0.781 & Yes \\
complexity & Qwen3-Next-80B & 3.171 & 1.514 & 1.657 & Yes \\
complexity & GPT-OSS-20B & 2.597 & 1.329 & 1.268 & Yes \\
complexity & Gemma-3-4B & 2.614 & 1.428 & 1.186 & Yes \\
complexity & Llama-3.2-3B & 2.528 & 1.381 & 1.147 & Yes \\
complexity & Llama-3.3-70B & 2.104 & 1.341 & 0.763 & Yes \\
complexity & Gemma-3-27B & 1.979 & 1.359 & 0.620 & Yes \\
complexity & GPT-OSS-120B & 1.936 & 1.344 & 0.592 & Yes \\
complexity & DeepSeek-v3.2 & 1.840 & 1.315 & 0.525 & Yes \\
complexity & qwen3-14b & 1.717 & 1.348 & 0.369 & Yes \\
empathy & Llama-3.2-3B & 3.900 & 1.318 & 2.582 & Yes \\
empathy & Gemma-3-4B & 3.181 & 1.354 & 1.827 & Yes \\
empathy & Qwen3-Next-80B & 3.213 & 1.469 & 1.744 & Yes \\
empathy & qwen3-14b & 2.421 & 1.294 & 1.127 & Yes \\
empathy & Gemma-3-27B & 2.197 & 1.318 & 0.879 & Yes \\
empathy & Llama-3.3-70B & 2.093 & 1.341 & 0.752 & Yes \\
empathy & GPT-OSS-20B & 1.866 & 1.287 & 0.579 & Yes \\
empathy & GPT-OSS-120B & 1.778 & 1.318 & 0.459 & Yes \\
empathy & DeepSeek-v3.2 & 1.778 & 1.333 & 0.445 & Yes \\
engagement & Qwen3-Next-80B & 3.119 & 1.475 & 1.644 & Yes \\
engagement & Llama-3.2-3B & 2.250 & 1.267 & 0.983 & Yes \\
engagement & Gemma-3-4B & 2.089 & 1.235 & 0.855 & Yes \\
engagement & Gemma-3-27B & 1.983 & 1.313 & 0.670 & Yes \\
engagement & DeepSeek-v3.2 & 1.930 & 1.378 & 0.552 & Yes \\
engagement & GPT-OSS-20B & 1.797 & 1.256 & 0.541 & Yes \\
engagement & Llama-3.3-70B & 1.867 & 1.344 & 0.523 & Yes \\
engagement & GPT-OSS-120B & 1.783 & 1.338 & 0.445 & Yes \\
engagement & qwen3-14b & 1.692 & 1.348 & 0.344 & Yes \\
relevance & Llama-3.2-3B & 2.478 & 1.100 & 1.378 & Yes \\
relevance & GPT-OSS-20B & 1.797 & 1.065 & 0.732 & Yes \\
relevance & Qwen3-Next-80B & 1.882 & 1.191 & 0.691 & Yes \\
relevance & Gemma-3-4B & 1.715 & 1.092 & 0.623 & Yes \\
relevance & Gemma-3-27B & 1.576 & 1.107 & 0.469 & Yes \\
relevance & GPT-OSS-120B & 1.514 & 1.078 & 0.436 & Yes \\
relevance & Llama-3.3-70B & 1.507 & 1.086 & 0.421 & Yes \\
relevance & qwen3-14b & 1.470 & 1.064 & 0.405 & Yes \\
relevance & DeepSeek-v3.2 & 1.450 & 1.084 & 0.365 & Yes \\
surprise & Llama-3.2-3B & 3.990 & 1.149 & 2.841 & Yes \\
surprise & Qwen3-Next-80B & 3.110 & 1.257 & 1.853 & Yes \\
surprise & Gemma-3-4B & 2.606 & 1.141 & 1.464 & Yes \\
surprise & Gemma-3-27B & 2.478 & 1.204 & 1.273 & Yes \\
surprise & qwen3-14b & 2.259 & 1.122 & 1.137 & Yes \\
surprise & Llama-3.3-70B & 2.258 & 1.125 & 1.134 & Yes \\
surprise & DeepSeek-v3.2 & 1.897 & 1.187 & 0.710 & Yes \\
surprise & GPT-OSS-20B & 1.531 & 1.059 & 0.472 & Yes \\
surprise & GPT-OSS-120B & 1.512 & 1.101 & 0.411 & Yes \\
\bottomrule
\end{tabular}
\end{table}

\section{Compute}
\label{app:compute}

All reported experiments were run on a single NVIDIA RTX 5090 GPU. The full set of main experiments, including Stage~1 human ruler fitting, Stage~2 judge calibration, Stage~3 leave-one-system-out evaluation, synthetic judge stress tests, and distributional-fidelity evaluation, required approximately \(35\) GPU-hours.

As a reference point, one full judge--dimension LOOCV run on SummEval, with \(17\) held-out system folds, required approximately \(20\) minutes of GPU time. At an estimated GPU rental price of \(0.60\) EUR per GPU-hour, this corresponds to approximately
\[
\frac{20}{60}\times 0.60 \approx 0.20
\]
EUR per judge--dimension run. The complete \(35\)-GPU-hour experiment therefore corresponds to an estimated GPU compute cost of
\[
35 \times 0.60 = 21.00
\]
EUR.

In addition to local GPU compute, LLM judge scoring was performed through OpenRouter. The total OpenRouter API cost for generating the judge scores used in the reported experiments was approximately \(100\) EUR. The total direct experimental cost, excluding researcher time, storage, and preliminary exploratory runs, was therefore approximately
\[
21.00 + 100.00 = 121.00
\]
EUR.

These estimates correspond to the final reported experiments only. They do not include earlier exploratory runs, failed model fits, prompt-development iterations, or additional ablations not included in the main paper.

\section{Mathematical details}
\label{app:math-details}

This appendix documents the identification conventions and diagnostic
quantities used by the framework. The goal is not to introduce new
psychometric theory, but to make explicit the assumptions behind the
linked-scale validation protocol.

\subsection{Location conventions for the human ruler}
\label{app:human-identification}

For a fixed rubric dimension, the Stage~1 human model is
\[
\eta^H_{sij}=\theta_s-\beta_i-\rho_j .
\]
The item and rater facets are zero-sum constrained,
\[
\sum_i\beta_i=0,\qquad \sum_j\rho_j=0,
\]
which fixes item difficulty and rater severity relative to the chosen
reference convention. System locations are not hard-centered; they receive a
zero-centered hierarchical prior,
\[
\theta_s=\sigma_\theta z_s,\qquad z_s\sim\mathcal N(0,1).
\]

Because the ordered cutpoints are also estimated, the absolute location of the
ordered-logistic scale is not identified by the likelihood alone: a common
translation of all system locations and cutpoints leaves the likelihood
unchanged. In the Bayesian model, this location is anchored by the combination
of the zero-centered system-location prior and the weakly centered cutpoint
prior. We therefore interpret all latent locations under this explicit Bayesian
anchoring convention, and all cross-fold comparisons are made only after affine
linking to the full-data human reference ruler.

\subsection{Judge severity and cutpoint translation}
\label{app:severity-cutpoint}

Stage~2 represents judge-specific scale use through judge-specific
ordered cutpoints \(\mathbf c^L_m\). A separate free judge-severity term
is not included in the main model because it is confounded with a common
translation of the judge cutpoints.

For an ordered-logistic model,
\[
P(Y\le k\mid \eta,\mathbf c_m)
=
\sigma(c_{m,k}-\eta).
\]
Suppose we added a judge-severity term \(\delta_m\), so that
\[
\eta^L_{sim}
=
\theta_s-\beta_i-\delta_m.
\]
For any \(t_m\in\mathbb R\), define
\[
\delta'_m=\delta_m+t_m,
\qquad
c'_{m,k}=c_{m,k}-t_m.
\]
Then
\[
\eta_{sim}^{L\prime}
=
\theta_s-\beta_i-\delta'_m
=
\eta^L_{sim}-t_m,
\]
and therefore
\[
c'_{m,k}-\eta_{sim}^{L\prime}
=
(c_{m,k}-t_m)-(\eta^L_{sim}-t_m)
=
c_{m,k}-\eta^L_{sim}.
\]
The ordered-logistic probabilities are unchanged. Thus a judge-severity
offset and a common cutpoint translation are observationally equivalent
unless additional constraints are imposed.

In the main model, we therefore absorb harshness or leniency into the
location of \(\mathbf c^L_m\). Threshold spread and spacing then describe
scale compression, expansion, or category-use differences on the
human-linked ruler.

\subsection{Signed-margin fidelity}
\label{app:nsmf-details}

For each system pair \((a,b)\), Stage~3 computes posterior predictive
pairwise probabilities
\[
g^H_{ab}
=
\mathbb E_{\pi^H_a,\pi^H_b}
\left[
\sigma(\theta^H_a-\theta^H_b)
\right],
\qquad
g^m_{ab}
=
\mathbb E_{\pi^m_a,\pi^m_b}
\left[
\sigma(\theta^m_a-\theta^m_b)
\right].
\]
We define signed margins
\[
\delta^H_{ab}=2g^H_{ab}-1,
\qquad
\delta^m_{ab}=2g^m_{ab}-1.
\]
The no-preference predictor corresponds to \(g_{ab}=1/2\), or
\(\delta_{ab}=0\). Normalized signed-margin fidelity is
\[
\mathrm{nSMF}_m
=
1-
\frac{
\sum_{a<b}(\delta^m_{ab}-\delta^H_{ab})^2
}{
\sum_{a<b}(\delta^H_{ab})^2
}.
\]
Thus \(\mathrm{nSMF}_m=1\) when the judge exactly recovers the human
signed margins, \(\mathrm{nSMF}_m=0\) when the judge is no better than
the no-preference predictor, and \(\mathrm{nSMF}_m<0\) when the judge is
worse than that baseline.

The decomposition follows by writing each signed margin as
\[
\delta = c\,s,
\qquad
c=|\delta|,
\qquad
s=\mathrm{sign}(\delta).
\]
Then
\[
(\delta^m-\delta^H)^2
=
(c^m s^m-c^H s^H)^2
=
(c^m)^2+(c^H)^2-2c^m c^H s^m s^H.
\]
Adding and subtracting \(2c^m c^H\) gives
\[
(\delta^m-\delta^H)^2
=
(c^m-c^H)^2
+
2c^m c^H(1-s^m s^H).
\]
The first term measures separation-strength mismatch: compression,
expansion, or failure to recover human decisiveness. The second term
measures certainty-weighted directional disagreement. Normalizing both
sums by \(\sum_{a<b}(\delta^H_{ab})^2\) yields
\[
\mathrm{nSMF}_m
=
1
-
L_{\mathrm{mag},m}
-
L_{\mathrm{dir},m}.
\]

\subsection{Predictive comparison geometry versus supportability}
\label{app:predictive-vs-dominance}

The framework uses two pairwise probabilities for different purposes.

For fidelity, we use posterior predictive probabilities
\[
g_{ab}
=
\mathbb E_{\pi_a,\pi_b}
\left[
\sigma(\theta_a-\theta_b)
\right].
\]
These quantify the comparison geometry implied by the latent ruler: both
direction and strength of preference.

For support-aware diagnostics, we use posterior mid-dominance:
\[
p_{ab}
=
P(\theta_a>\theta_b\mid D)
+\tfrac12 P(\theta_a=\theta_b\mid D).
\]
These quantify whether the available finite-sample evidence supports a
directional distinction. They are therefore used for supported resolution
and false separation rate.

The distinction is important. A pair may have a meaningful predictive
margin under the fitted ruler while still having insufficient posterior
dominance support under the available data. Conversely, a support
diagnostic alone does not measure whether a judge preserves the human
comparison geometry. We therefore use \(g_{ab}\) for nSMF and
\(p_{ab}\) for supportability and FSR.

\subsection{Empirical transfer intervals}
\label{app:transfer-intervals}

For uncertainty-aware reporting, we compute empirical transfer intervals
from LOOCV residuals. For held-out system \(s\) and judge \(m\), let
\[
e_s^m
=
\left|
\hat\theta^H_s-\hat\theta^m_s
\right|
\]
be the absolute residual between the human-reference and judge-based
posterior mean system locations. We also compute a normalized residual
\[
e^m_{s,\mathrm{norm}}
=
\frac{
e_s^m
}{
\hat\sigma^m_s+\epsilon
},
\]
where \(\hat\sigma^m_s\) is the judge posterior standard deviation.

For each judge and dimension, we compute empirical quantiles
\[
q_m
=
Q_{1-\alpha}\{e_s^m\}_s,
\qquad
q^n_m
=
Q_{1-\alpha}\{e^m_{s,\mathrm{norm}}\}_s.
\]
The corresponding raw and normalized intervals are
\[
\left[
\hat\theta^m_s \pm q_m
\right],
\qquad
\left[
\hat\theta^m_s
\pm
q^n_m(\hat\sigma^m_s+\epsilon)
\right].
\]

Coverage is evaluated on the same out-of-fold residual
collection used to determine the quantiles, so it is a
calibration summary rather than an independent coverage
evaluation.

We report empirical coverage and full-width. These intervals are descriptive
residual-calibration diagnostics. Because LOOCV folds are dependent and
the number of systems is small, we do not claim exact finite-sample
conformal validity.

\subsection{Distributional prediction and ordinal EMD}
\label{app:distributional-prediction}

For distributional substitution, we map a judge-based posterior back
through the human response model. For a held-out system--item pair, the
predicted human score distribution is
\[
p(y=k\mid D^m_s, i)
=
\iint
p_H(y=k\mid \theta_s,\beta_i,\rho,\mathbf c^H)
\,
p(\theta_s\mid D^m_s)
\,
p(\rho)
\,d\theta_s\,d\rho .
\]
This is a mixture of valid ordered-logistic distributions and therefore
defines a valid categorical distribution over \(k=1,\ldots,K\).

We compare this predicted distribution against the empirical human score
histogram using ordinal Earth Mover's Distance. The ground cost is
derived from the fold-specific human cutpoints. Given ordered cutpoints
\(\tau=(\tau_1,\ldots,\tau_{K-1})\), we define category locations by
interior midpoints,
\[
x_k=\frac{1}{2}(\tau_{k-1}+\tau_k),
\]
with endpoint locations extrapolated from the nearest threshold gaps.
Adjacent transport costs are then
\[
d_k = x_{k+1}-x_k,
\qquad k=1,\ldots,K-1,
\]
optionally normalized to have mean one. This makes EMD sensitive to the
human ruler's learned ordinal geometry rather than assuming unit-spaced
Likert categories.

\subsection{Benchmark information and CSEM}
\label{app:benchmark-information}

Stage~1 summarizes ruler precision through an information curve over the
human-linked system scale. For a fixed dimension, let
\(\tau_1<\cdots<\tau_{K-1}\) denote the fitted human cutpoints, with
\(\tau_0=-\infty\) and \(\tau_K=\infty\). For an observation associated with
item \(i\) and rater \(j\), the linear predictor at candidate system location
\(\theta\) is
\[
\eta_{ij}(\theta)=\theta-\widehat{\beta}_i-\widehat{\rho}_j .
\]
Under the ordered-logistic model, the probability of category \(k\) is
\[
p_k(\eta_{ij}(\theta))
=
\sigma(\eta_{ij}(\theta)-\tau_{k-1})
-
\sigma(\eta_{ij}(\theta)-\tau_k),
\qquad k=1,\ldots,K,
\]
where \(\sigma(x)=(1+\exp(-x))^{-1}\), with the convention
\(\sigma(\eta-\tau_0)=1\) and \(\sigma(\eta-\tau_K)=0\). Since
\(\partial\eta_{ij}(\theta)/\partial\theta=1\), the observation-level Fisher
information for \(\theta\) is
\[
\mathcal I_{ij}(\theta)
=
\sum_{k=1}^{K}
\frac{
\left[
\frac{\partial}{\partial \theta}
p_k(\eta_{ij}(\theta))
\right]^2
}{
p_k(\eta_{ij}(\theta))
}.
\]
Equivalently, for finite cutpoints,
\[
\frac{\partial}{\partial \theta}
p_k(\eta_{ij}(\theta))
=
\sigma'(\eta_{ij}(\theta)-\tau_{k-1})
-
\sigma'(\eta_{ij}(\theta)-\tau_k),
\]
with endpoint derivatives equal to zero.

We aggregate information over the empirical annotation design:
\[
\mathcal I^{\mathrm{bench}}(\theta)
=
\frac{1}{S}
\sum_{(s,i,j)\in D_H}
\mathcal I_{ij}(\theta),
\]
where the factor \(1/S\) makes the curve correspond to a typical evaluated
system rather than to the full benchmark as a single pooled measurement
instrument. The conditional standard error of measurement is then
\[
\mathrm{CSEM}(\theta)
=
\left[
\mathcal I^{\mathrm{bench}}(\theta)
\right]^{-1/2}.
\]
For the benchmark card, we evaluate this curve on a grid and report the worst
precision over the occupied region \(R_{80}\), the central \(80\%\) of fitted
human system locations:
\[
\mathrm{CSEM}^{80}
=
\sup_{\theta\in R_{80}}
\mathrm{CSEM}(\theta),
\qquad
\Delta^{95}
=
1.96\sqrt{2}\,\mathrm{CSEM}^{80}.
\]
The \(\sqrt{2}\) factor approximates the standard error of a difference between
two independently measured system locations with comparable conditional
precision.

\newpage
\section*{NeurIPS Paper Checklist}

\begin{enumerate}

\item {\bf Claims}
    \item[] Question: Do the main claims made in the abstract and introduction accurately reflect the paper's contributions and scope?
    \item[] Answer: \answerYes{} %
    \item[] Justification: The abstract and introduction state the paper's scope as benchmark-conditional LLM-judge validation, not universal judge selection. The main claims are matched by the synthetic stress tests, Stage~1--3 audits, and distributional EMD results.

\item {\bf Limitations}
    \item[] Question: Does the paper discuss the limitations of the work performed by the authors?
    \item[] Answer: \answerYes{} %
    \item[] Justification: The paper includes a dedicated Limitations section discussing benchmark-relative validity, the need for disaggregated item/rater-level ratings, unidimensionality assumptions, operational thresholds, and instability from small system counts.

\item {\bf Theory assumptions and proofs}
    \item[] Question: For each theoretical result, does the paper provide the full set of assumptions and a complete (and correct) proof?
    \item[] Answer: \answerYes{} %
    \item[] Justification: The paper does not present new formal theorems, but the mathematical derivations used by the method are stated with their assumptions. See Appendix~\ref{app:math-details}.

    \item {\bf Experimental result reproducibility}
    \item[] Question: Does the paper fully disclose all the information needed to reproduce the main experimental results of the paper to the extent that it affects the main claims and/or conclusions of the paper (regardless of whether the code and data are provided or not)?
    \item[] Answer: \answerYes{} %
    \item[] Justification: The paper specifies the datasets, system definitions, judge pool, preprocessing conventions, Bayesian model structure, sampling settings, cross-validation protocol, thresholds, and metrics in the Experimental Setup and Appendix. Full Stage~1, Stage~2, Stage~3, synthetic, and distributional results are also reported in the appendix.

\item {\bf Open access to data and code}
    \item[] Question: Does the paper provide open access to the data and code, with sufficient instructions to faithfully reproduce the main experimental results, as described in supplemental material?
    \item[] Answer: \answerYes{} %
    \item[] Justification: The repository linked in the paper provides
the evaluation code, configurations, synthetic perturbation suite,
and reproduction instructions. The appendix documents the datasets,
preprocessing, model specifications, sampling settings,
cross-validation protocol, thresholds, compute requirements,
and metrics.

\item {\bf Experimental setting/details}
    \item[] Question: Does the paper specify all the training and test details (e.g., data splits, hyperparameters, how they were chosen, type of optimizer) necessary to understand the results?
    \item[] Answer: \answerYes{} %
    \item[] Justification: The Experimental Setup and Appendix~\ref{app:implementation-details} describe the LOOCV system-level splits, Stage~1 and Stage~2 model priors, PyMC/NumPyro sampling settings, anchor-draw marginalization, grid size, thresholds \(\tau_H,\tau_L\), FSR tolerance, and distributional EMD construction.

\item {\bf Experiment statistical significance}
    \item[] Question: Does the paper report error bars suitably and correctly defined or other appropriate information about the statistical significance of the experiments?
    \item[] Answer: \answerNo{} %
    \item[] Justification: We do not report classical significance tests or independent-run error bars because the available benchmarks have few systems and LOOCV folds are dependent. Instead, we report full fold-aggregated metrics, empirical transfer intervals with coverage, and complete per-judge/per-dimension tables; the paper explicitly treats these as diagnostic evidence rather than high-powered significance claims.

\item {\bf Experiments compute resources}
    \item[] Question: For each experiment, does the paper provide sufficient information on the computer resources (type of compute workers, memory, time of execution) needed to reproduce the experiments?
    \item[] Answer: \answerYes{} %
    \item[] Justification:  Appendix~\ref{app:compute} reports the GPU
model, approximate total GPU time, a representative LOOCV runtime,
and API costs, and identifies excluded exploratory computation.
Appendix~\ref{app:implementation-details} gives the software stack
and sampling settings.
    
\item {\bf Code of ethics}
    \item[] Question: Does the research conducted in the paper conform, in every respect, with the NeurIPS Code of Ethics \url{https://neurips.cc/public/EthicsGuidelines}?
    \item[] Answer: \answerYes{} %
    \item[] Justification:  The work uses existing public benchmark datasets and model outputs for methodological evaluation. We do not collect new human-subject data, attempt to deanonymize participants, release high-risk generative models, or deploy systems for consequential decision-making.

\item {\bf Broader impacts}
    \item[] Question: Does the paper discuss both potential positive societal impacts and negative societal impacts of the work performed?
    \item[] Answer: \answerYes{} %
    \item[] Justification: The Discussion and Limitations describe the positive impact of reducing overclaiming in LLM-based evaluation and the risks of misuse if judge outputs are treated as universally valid substitutes for human evaluation. The paper emphasizes that judge-based claims should be restricted or refused when the benchmark or judge pool does not support them.
    
\item {\bf Safeguards}
    \item[] Question: Does the paper describe safeguards that have been put in place for responsible release of data or models that have a high risk for misuse (e.g., pre-trained language models, image generators, or scraped datasets)?
    \item[] Answer: \answerNA{} %
    \item[] Justification: The paper does not release new pretrained models, image generators, scraped datasets, or other high-risk dual-use assets. The released assets are code, configurations, audit tables, and derived evaluation artifacts for reproducing the methodological experiments.

\item {\bf Licenses for existing assets}
    \item[] Question: Are the creators or original owners of assets (e.g., code, data, models), used in the paper, properly credited and are the license and terms of use explicitly mentioned and properly respected?
    \item[] Answer: \answerYes{} %
    \item[] Justification: The paper cites the original SummEval, HiTZ-BASSE and HANNA datasets and lists the LLM judge configurations used in the experiments. Dataset access and licensing information are documented in the appendix and supplementary reproduction package; models are used according to their public access terms.

\item {\bf New assets}
    \item[] Question: Are new assets introduced in the paper well documented and is the documentation provided alongside the assets?
    \item[] Answer: \answerYes{} %
    \item[] Justification: The evaluation code, synthetic perturbation suite, and derived audit and result artifacts are documented in the repository linked in the paper, including instructions for reproducing the experiments. The appendix provides methodological, implementation, and compute details. Third-party datasets and model outputs remain subject to their respective licensing conditions.

\item {\bf Crowdsourcing and research with human subjects}
    \item[] Question: For crowdsourcing experiments and research with human subjects, does the paper include the full text of instructions given to participants and screenshots, if applicable, as well as details about compensation (if any)? 
    \item[] Answer: \answerNA{}. %
    \item[] Justification: The paper does not conduct new crowdsourcing or human-subject experiments. It reuses existing public benchmark annotations and evaluates LLM judges against those previously collected ratings.

\item {\bf Institutional review board (IRB) approvals or equivalent for research with human subjects}
    \item[] Question: Does the paper describe potential risks incurred by study participants, whether such risks were disclosed to the subjects, and whether Institutional Review Board (IRB) approvals (or an equivalent approval/review based on the requirements of your country or institution) were obtained?
    \item[] Answer: \answerNA{} %
    \item[] Justification: The paper does not collect new data from human subjects and does not interact with participants. It analyzes existing benchmark annotations, so no new IRB or equivalent human-subjects review was required for the experiments reported here.

\item {\bf Declaration of LLM usage}
    \item[] Question: Does the paper describe the usage of LLMs if it is an important, original, or non-standard component of the core methods in this research? Note that if the LLM is used only for writing, editing, or formatting purposes and does \emph{not} impact the core methodology, scientific rigor, or originality of the research, declaration is not required.
    \item[] Answer:  \answerYes{} %
    \item[] Justification: LLMs are central objects of study in the paper: nine LLM judge configurations are evaluated as candidate measurement instruments. The Experimental Setup and Appendix~\ref{app:judge-models} describe the judge models, score format, and how their outputs are used in the framework.

\end{enumerate}

\end{document}